\pdfoutput=1
\documentclass[10pt,a4paper]{article}

\usepackage[margin=2.2cm]{geometry}
\usepackage[utf8]{inputenc}
\usepackage[T1]{fontenc}
\usepackage{lmodern}
\usepackage{microtype}
\usepackage{amsmath,amssymb,amsfonts}
\usepackage{graphicx}
\graphicspath{{./}{../}}
\usepackage{booktabs}
\usepackage{multirow}
\usepackage{array}
\usepackage{placeins}
\usepackage{xcolor}
\usepackage[numbers,sort&compress]{natbib}
\usepackage[colorlinks=true,linkcolor=blue!60!black,citecolor=blue!60!black,urlcolor=blue!60!black,pdfauthor={Daichi Watanabe},pdftitle={RefractLoop: Decoupling Write Boundaries from Read Depth for Memory-Preserving Hierarchical Recursion}]{hyperref}

\title{\textbf{RefractLoop: Decoupling Write Boundaries from Read Depth\\for Memory-Preserving Hierarchical Recursion}}

\author{\textbf{Daichi Watanabe}\\
Independent Researcher\\
X: \texttt{@chitatap\_lab} \quad GitHub: \url{https://github.com/i-Qbu/singul}}

\date{December 27, 2026 \quad {\small (Version 4.0; initial v1 release: December 16, 2026; v3: December 18, 2026)}}

\begin{document}
\maketitle

\begin{abstract}
Why do token-level adaptive-depth Transformers lose their predicted efficiency gains when executed in closed-loop autoregressive generation, and how can variable per-token recursion be reconciled with an uncorrupted key-value (KV) memory and real single-conversation wall-clock speedups? In autoregressive language modeling, halting early at position $t$ leaves shallower KV representations in shared caches, degrading the context read by future tokens $t' > t$.
Using an exact four-way decomposition ($F/I/M/J$), we isolate this cross-token externality in a shared-KV recursive baseline ($R_3$): $(J-F)/(M-I)$ accounts for $77.3\%$ of the closed-loop gap for probe~$A$ and $79.9\%$ for probe~$G$.
Training with stochastic mixed-depth caches ($R_4$) reduces $J-F$ to $+0.000052\text{ bpb}$ on the replayed trajectory and $-0.000237\text{ bpb}$ after reselection, yet degrades uniform-depth base accuracy by $+0.39\%$ in bits per byte (bpb), whereas naive write-once decoupling ($R_5$-FlatSep) removes $J-F$ at the cost of a $-0.6873\%$ base-quality penalty.
To resolve this structural trade-off, we introduce \textbf{RefractLoop} (formerly \textbf{R8-K2} in the v1 preprint), a write-decoupled hierarchical recursive architecture ($4.51\text{M}$ base parameters, $K=2$ loops) that: (i)~writes read-only KV memory exactly once from a causal lower layer, keeping the persistent state independent of read depth for a fixed token sequence and prescribed exit decisions; (ii)~reverses the write-once tax via top-down coarse-to-fine-to-word attention with parent weight propagation ($+\log \alpha_p \to +\log \beta_s$); (iii)~replaces language-specific punctuation rules with a 2-channel H-Net cosine-dissimilarity boundary router trained end-to-end via causal exponential moving average (EMA) smoothing without hand-coded character rules ($91.18\%$--$93.77\%$ of Loop-1 attention rows removed across three domains in clean 3-seed replication); and (iv)~pairs an asymmetric feed-forward network (FFN; $512/2048$ channels across Loops~1/2) with halting without an extra vocabulary projection ($p_1$-free, $0.30\%$ FLOPs).

Nominal budgets and realized inference FLOPs are reported separately in units of the fixed two-loop shared-KV baseline cost $B$ defined per model scale and context length.
At $4.51\text{M}$ parameters and $\text{ctx}=512$, across clean serialized-init 3-seed replications (Exps.~091--092, memory-isolation negative controls $0.000$ across all 18 checks), \texttt{RefractLoop-Full} Fixed-2 achieved:
on Japanese Wikipedia ($1.8464\text{ bpb}$ at $1.014B$), $+3.52\%$ vs.\ equal-update $T_{\mathrm{std,eq}}$ (8,192 upd), $+0.43\%$ $[+0.21, +0.64]$ vs.\ estimated training-FLOPs-matched $T_{\mathrm{std,eq,match}}$ (9,894 upd), $+0.26\%$ vs.\ \texttt{RandEMA}, and $+1.47\%$ (3/3 seeds) for $0.8B$ dynamic routing vs.\ static $F_{\mathrm{mix}}$;
on English Wikipedia ($2.1291\text{ bpb}$ at $1.013B$), $+4.37\%$ vs.\ 8,192-upd $T_{\mathrm{std,eq}}$, $+0.27\%$ $[-0.29, +0.84]$ vs.\ 9,913-upd $T_{\mathrm{std,eq,match}}$, $+1.15\%$ vs.\ \texttt{RandEMA}, and $+1.87\%$ (3/3) at $0.8B$ vs.\ $F_{\mathrm{mix}}$;
and on document-shuffled Python code ($1.2928\text{ bpb}$ at $1.027B$), $-14.24\%$ vs.\ 8,192-upd $T_{\mathrm{std,eq}}$ ($1.1317$) and $-18.53\%$ vs.\ 10,335-upd $T_{\mathrm{std,eq,match}}$ ($1.0907$), while retaining $+2.34\%$ (3/3) vs.\ \texttt{RandEMA} and $+2.61\%$ (3/3) at $0.8B$ vs.\ $F_{\mathrm{mix}}$.
On the frozen Japanese Wikipedia \texttt{sealed\_test} (Exp.~087, seed~67, 954 articles, $1{,}055{,}502$ tokens), Fixed-2 ($1.013B$) reduced bpb by $3.85\%$ at equal updates and $0.96\%$ at matched estimated training FLOPs, and $0.8B$ dynamic routing ($0.797B$) beat $F_{\mathrm{mix}}$ by $1.46\%$ and $T_{\mathrm{std,eq,match}}$ by $0.46\%$.
On one Tesla~P40 (Exp.~085), Dyn08B achieved $2.8195\times$ prefill and $1.6871\times$ 128-token greedy decode $p_{05}$ throughput vs.\ $T_{\mathrm{std,eq,match}}$ ($1.7625\times$ greedy / $1.9742\times$ teacher-forced on 4,000-token runs with 512-token resets).

In a formal 3-seed (\texttt{67/68/69}) scale and context-length extrapolation at \textbf{$15.84\text{M}$ parameters and $\text{ctx}=1024$} on Japanese Wikipedia \texttt{dev} (Exp.~093, 320 articles, 6/6 fixed-sequence memory-isolation checks $=0.000$), \texttt{Full Fixed-2} ($1.773958\text{ bpb}$, $1.0179B$) beats estimated training-FLOPs-matched $T_{\mathrm{std,eq,match}}$ ($1.801858\text{ bpb}$, $0.9805B$, 9,381 upd) by $+1.5484\%$ $[+1.3260, +1.7709]$ (3/3 seeds; $+1.2581\%$ on seeds 68--69), and \texttt{Full 0.8B coop\_direct} ($1.783550\text{ bpb}$, $0.799974B$) beats self-$F_{\mathrm{mix}}$ ($1.809516\text{ bpb}$, $0.800000B$ expected) by $+1.4350\%$ $[+1.3615, +1.5206]$ (3/3) and $1.0B$ $T_{\mathrm{std,eq,match}}$ by $+1.0160\%$ $[+0.7861, +1.2419]$ (3/3).
At $15.84\text{M}$, however, \texttt{Full} trails \texttt{RandEMA} in the 3-seed aggregate ($-0.4039\%$ $[-0.4926, -0.3181]$ at Fixed-2; $-0.7070\%$ at Fixed-1; mixed sign across seeds), so we do not claim consistent learned-boundary superiority or isolate gains to a single component.
On one Tesla~P40 (Exp.~093, seed~67, 60 inputs, 6-order alternation), $15.84\text{M}$ Dyn08B achieved $4.001\times$ 1,024-token prefill $p_{05}$ throughput ($36{,}663 \to 146{,}688\text{ tok/s}$), $1.291\times$ 128-token free-generation decode vs.\ $T_{\mathrm{std,eq,match}}$ ($0.993\times$ $[0.988, 0.995]$ vs.\ Fixed-2), $1.114\times$ teacher-forced 1,024-token decode vs.\ Fixed-2, and $44.12\%$ continuous $512+128$-token free-generation halting (up from $22.92\%$ at $4.51\text{M}$).
Appendix~\ref{app:exp094} records an exploratory single-seed check at $96.70\text{M}$ parameters ($\text{ctx}=1024$, A100, 4,096 equal updates, $+5.1519\%$ point estimate, $0.000$ isolation error, $94.55\%$ row reduction) with explicit methodological caveats; retraining variance across fresh splits, cross-corpus transfer, and 3-seed free-generation/speed validation remain untested.
\end{abstract}

\section{Introduction}
\label{sec:intro}

Standard decoder-only Transformers apply identical computational depth to every token, spending the same floating-point operations and memory reads on predictable function words as on high-uncertainty content tokens.
In our initial profiling of single-conversation, batch-1 inference on a frozen 552B sparse Mixture-of-Experts model~\citep{singul1profiling2026}, we observed that host memory traffic caps exact full-model verification, while in a 130-update smoke test of a sub-millisecond GPU-resident compact core ($0/32$ retrieval hits), $84\%$ of trainable parameters resided in the 129,280-token vocabulary projection---an observation that motivated exploring compact tied representations alongside adaptive-depth recursion such as Adaptive Computation Time (ACT)~\citep{graves2016act}, PonderNet~\citep{banino2021pondernet}, Mixture-of-Recursions (MoR)~\citep{bae2025mor}, and dynamic hierarchical chunking such as H-Net~\citep{hwang2025hnet}.

Combining token-level early halting with autoregressive KV caching, however, triggers a structural failure mode that independent per-position evaluations conceal: \emph{when token $t$ halts early at loop $a_t = 1$, the key-value representation it writes into a shared cache is shallower than expected by future tokens $t' > t$ that execute deeper loops.}
In closed-loop autoregressive execution ($M$), this cross-token KV-history corruption erases or reverses the efficiency gains predicted by independent exit tables ($I$).
On our shared-KV recursive baseline ($R_3$), an exact four-way decomposition ($F/I/M/J$) reveals that $(J - F)/(M - I)$ accounts for $77.3\%$ of the closed-loop degradation for probe~$A$ ($M - I = +0.0097\text{ bpb}$) and $79.9\%$ for probe~$G$, turning an apparent independent improvement into a $-0.42\%$ closed-loop loss.

Two straightforward remedies fail for complementary reasons.
Training with stochastic mixed-depth KV caches ($R_4$) reduces $J - F$ to $+0.000052\text{ bpb}$ on the replayed trajectory and $-0.000237\text{ bpb}$ after reselection, yet degrades uniform-depth base quality by $+0.39\%$ because shared attention weights must simultaneously accommodate incompatible KV depth distributions.
Conversely, writing KV states only once from a lower non-recursive layer ($R_5$-FlatSep) eliminates $J - F$ identically for a fixed token sequence and prescribed exit decisions, yet imposes a direct base-quality penalty: FlatSep scores $2.092005\text{ bpb}$ at fixed depth two and $2.091115\text{ bpb}$ for its cost-matched mixture, trailing $R_3$ by $-0.6873\%$.

Breaking this dilemma requires an architecture that preserves exact depth-invariant KV memory while recovering multi-scale representational richness inside the recursive reader itself.
We introduce \textbf{RefractLoop} (presented as \textbf{R8-K2} in the v1 preprint; code and research notes at \url{https://github.com/i-Qbu/singul/tree/main/research/r8-k2}), a write-decoupled hierarchical recursive language model that couples a write-once read-only KV cache with parent-weighted coarse-to-fine-to-word reading, causal 2-channel H-Net segmentation, asymmetric FFN widths, and vocabulary-projection-free halting.
Serving as the architectural bridge in the Singul series between hardware-level batch-1 profiling~\citep{singul1profiling2026} and our subsequent variational free-energy formulation of exact zero-distortion block skipping and relational delegation (\emph{Staton}~\citep{singul3staton2026}), this paper establishes six contributions:
\begin{enumerate}
    \item \textbf{Exact KV-History Diagnosis ($F/I/M/J$) and Structural Elimination (Section~\ref{sec:diagnosis}):} Formalizing the exact identity $M - I = (J - F) + [(F - I) - (J - M)]$ across $262{,}299$ validation positions shows that $(J-F)/(M-I)$ reaches $77.3\%$ for probe~$A$ and $79.9\%$ for probe~$G$ on $R_3$, while falsifying curvature-feature attribution ($\Delta r = -0.00015$) and multi-scale selector feature expansion. Decoupling KV writes to a single causal lower layer keeps persistent state independent of read depth for fixed sequences and prescribed exits, returning $0.000$ across every isolation check.
    \item \textbf{Top-Down Hierarchical Recursion with Rule-Free Causal Boundaries (Section~\ref{sec:method}):} Coarse-to-fine-to-word attention with parent weight propagation ($+\log \alpha_p \to +\log \beta_s$, $+0.61\%$ over count-only hierarchy) reverses the write-once accuracy tax. After documenting the gradient-variance failure of counterfactual 1-position boundary estimators ($R_{6a}$), an H-Net-style 2-channel cosine-dissimilarity router with causal EMA smoothing and ratio loss ($R_7$-HNet) removes $91.18\%$--$93.77\%$ of Loop-1 attention rows across three domains without hand-coded character rules.
    \item \textbf{Asymmetric FFN, Projection-Free $p_1$-Free Halting, and $K=2$ Pruning (Section~\ref{sec:method}):} Conditioning halting on Loop-1 hidden states and hierarchical attention entropies eliminates the $11.6\%$--$13.6\%$ vocabulary-projection ($D \times V$) selector tax ($p_1$-free, $0.30\%$ FLOPs). Pairing this gate with asymmetric FFN widths ($512\text{ch}$ in Loop~1 vs.\ $2048\text{ch}$ in Loop~2) and auditing frozen 2-exit vs.\ 4-exit routing---where \texttt{coop\_direct} selects neither exit~3 nor exit~4 at $0.8B$ or $1.0B$---justifies a clean $K=2$ design.
    \item \textbf{Clean 3-Domain 3-Seed Replication, Sealed-Test, and P40 Verification at $4.51\text{M}$ (Sections~\ref{sec:results}--\ref{sec:speed}):} Across serialized-init 3-seed replications on Japanese Wikipedia, English Wikipedia, and document-shuffled Python code (Exps.~090A, 091, 092), a one-shot SHA-256-frozen Japanese Wikipedia \texttt{sealed\_test} (Exp.~087, seed~67, 954 articles, $1{,}055{,}502$ tokens), and a standalone C++20/CUDA single-conversation ($B=1$) engine on a Tesla~P40 (Exp.~085, verified via $2{,}429$-token lossless integer cumulative distribution function [CDF] arithmetic coding), RefractLoop delivers $2.8195\times$ prefill and $1.6871\times$ 128-token greedy decode $p_{05}$ speedups ($1.7625\times$ greedy / $1.9742\times$ teacher-forced on 4,000-token runs with 512-token resets) while delineating concrete applicability boundaries on Python code.
    \item \textbf{Frozen-Weight Intervention and Post-Hoc Diagnostics (Section~\ref{sec:diagnostics}):} A frozen-weight intervention verifies active coarse-to-fine parent-bias compensation across quintiles rather than over-constraint (Exp.~090B); fixed-sequence replay of 4,000-token free-generated traces confirms zero code-path discrepancy ($0/40{,}000$) where low Loop-1 halting ($5.78\%$ vs.\ $42.93\%$) co-occurred with high greedy 8-gram repetition ($97.34\%$ vs.\ $1.24\%$, Exp.~090C); and a single-seed (seed~67) Python per-position loss breakdown ($+0.2082\text{ bpb}$ vs.\ $T_{\mathrm{std,eq,match}}$, Exp.~092) shows that reappearing identifiers contribute $34.30\%$ of the loss gap on $13.65\%$ of bytes ($3.8$--$4.8\times$ the per-byte gap of first-seen identifiers), whereas \texttt{indent >= 2} accounts for $82.18\%$ of the loss gap across $82.24\%$ of bytes (roughly proportional to byte volume across overlapping axes).
    \item \textbf{Scale and Context-Length Extrapolation at $15.84\text{M}$ ($\text{ctx}=1024$) and Exploratory $96.70\text{M}$ Check (Section~\ref{sec:exp093}, Appendix~\ref{app:exp094}):} In a formal 3-seed replication at $15.84\text{M}$ parameters and $\text{ctx}=1024$ on Japanese Wikipedia \texttt{dev} (Exp.~093), RefractLoop-Full beats estimated training-FLOPs-matched $T_{\mathrm{std,eq,match}}$ at both $1.0B$ ($+1.5484\%$, 3/3 seeds) and $0.8B$ ($+1.0160\%$, 3/3 seeds), retains $+1.4350\%$ $0.8B$ dynamic routing over self-$F_{\mathrm{mix}}$ (3/3), reaches $4.001\times$ prefill $p_{05}$ throughput on a single Tesla~P40 (seed~67), and recovers continuous free-generation halting to $44.12\%$, while transparently documenting a seed-dependent \texttt{Full} vs.\ \texttt{RandEMA} reversal ($-0.4039\%$ at Fixed-2) and an exploratory single-seed $96.70\text{M}$ check (Exp.~094).
\end{enumerate}

\section{Related Work and Context in the Singul Series}
\label{sec:related}

Understanding why RefractLoop separates write boundaries from recursive read depth requires situating the architecture relative to prior adaptive-depth models, dynamic chunkers, and exact-parity evaluation protocols. Below we review these three threads and clarify how RefractLoop connects the empirical findings of Paper~1~\citep{singul1profiling2026} to the theoretical formulation of Paper~3~\citep{singul3staton2026}.

\paragraph{Adaptive Computation and Recursive Transformers.}
ACT~\citep{graves2016act} and PonderNet~\citep{banino2021pondernet} introduced differentiable halting mechanisms for recurrent networks, regulating expected compute via ponder penalties or geometric priors.
Mixture-of-Recursions (MoR)~\citep{bae2025mor} brought token-level dynamic recursion to decoder-only Transformers with weight sharing across loops.
Whenever recursive blocks both read from and write back into a shared KV cache, however, early-halting positions leave shallower KV entries for downstream tokens.
Our $F/I/M/J$ decomposition directly isolates this cross-token externality and proves empirically that structural write-read decoupling removes it identically without sacrificing base quality once paired with hierarchical top-down reading.
Complementarily, Token-Anchored Latent Attention (TALA)~\citep{zheng2026tala} compresses the KV cache across recurrent passes in looped Transformers by anchoring a shared base derived from initial embeddings and adding small step-wise updates in later passes.
This contrasts with the strictly isolated read-only memory setting in Section~\ref{sec:method}, where lower-layer summaries are written once before recursion so that variable-depth Loop~2 reads cannot modify cached representations seen by subsequent tokens.

\paragraph{Hierarchical Sequence Compression and Dynamic Chunking.}
H-Net~\citep{hwang2025hnet} demonstrated end-to-end dynamic chunking using adjacent-state cosine dissimilarity, a smoothing module for stable gradients, and a ratio loss to prevent boundary collapse.
RefractLoop adapts 2-channel H-Net routing and ratio regularization to a \emph{strictly causal, write-decoupled} setting: two nested boundary channels (coarse and fine) pool read-only lower-layer summaries for Loop~1, while parent attention log-probabilities ($\log \alpha_p, \log \beta_s$) bias finer-grained reads in Loop~2.

\paragraph{Compression-Based Evaluation and Role in the Singul Trilogy.}
Following \citet{deletang2024lmcompression}, we measure language modeling fidelity in bits per byte (bpb) and verify our standalone C++20/CUDA engine through lossless integer-CDF arithmetic coding and decoding.
Within the Singul series, Paper~1~\citep{singul1profiling2026} observed sub-millisecond single-conversation execution in a 4-layer Tesla~P40 core alongside an $84\%$ trainable-parameter share in a $V=129{,}280$ vocabulary head during a short smoke run, motivating compact tied byte-pair encoding (BPE) representations, write-decoupled hierarchical summaries, and $K=2$ dynamic halting in RefractLoop; in turn, RefractLoop's empirical boundary conditions---soft parent log-biases that never produce exact zero weights, scale-dependent boundary learning at $15.84\text{M}$, and symbol-tracking limits on Python---motivated the variational zero-distortion block-skipping and relational Schur-delegation framework developed in Paper~3 (\emph{Staton}~\citep{singul3staton2026}).

\section{Diagnosing the KV History Penalty (\texorpdfstring{$F/I/M/J$}{F/I/M/J} Decomposition)}
\label{sec:diagnosis}

Before proposing a new architecture, we must isolate why shared-KV adaptive recursion degrades in closed-loop generation and verify whether simpler selector features or mixed-depth training can resolve the loss. In this section, we derive an exact four-way loss identity ($F/I/M/J$) and evaluate both feature-level and training-level remedies under controlled FLOPs budgets.

Consider an autoregressive recursive model with maximum depth $K=4$ and a per-token halting trajectory $a = (a_1, \dots, a_T) \in \{1, \dots, K\}^T$.
To separate intrinsic per-token exit quality from cross-token KV-history mismatch, we define four exact evaluations on the same dataset (in bpb, lower is better):
\begin{itemize}
    \item $F$: \textbf{Fixed uniform depth} (all tokens execute depth $k=2$, reading uniform depth-2 KV history).
    \item $I$: \textbf{Independent-table expectation} (each token $t$ uses its exit-$a_t$ loss evaluated under \emph{uniform} full-depth KV history, ignoring downstream history shifts).
    \item $M$: \textbf{Closed-loop measured execution} (each token $t$ executes depth $a_t$ and writes its depth-$a_t$ KV state, which all subsequent tokens $t' > t$ must read).
    \item $J$: \textbf{Mixed-history, fixed-2 read} (each token $t$ writes its depth-$a_t$ KV state as in $M$, but every token is forced to \emph{read} and predict at depth~2).
\end{itemize}
These four quantities obey the exact algebraic identity:
\begin{equation}
    M - I \;=\; \underbrace{(J - F)}_{\text{KV-history penalty}} \;+\; \underbrace{\big[(F - I) - (J - M)\big]}_{\text{interaction term}}.
    \label{eq:fimj}
\end{equation}
Furthermore, let $w_t$ denote the total downstream loss perturbation on positions $t' > t$ caused by flipping a single token $t$'s halting depth.

\paragraph{Empirical Finding 1: KV-History Corruption Dominates Closed-Loop Loss (Exp.~073).}
Cross-token KV-history mismatch accounts for nearly four-fifths of the gap between independent halting predictions and actual closed-loop generation.
On a $3.41\text{M}$-parameter shared-KV recursive model ($R_3$, $d=256$, 1 lower + 2 shared layers, trained for 4,096 updates on $16.78\text{M}$ Japanese Wikipedia tokens) evaluated on \texttt{dev} (320 articles, $262{,}299$ positions) at budget $2.0$ loops (with 5-fold article-level $\lambda$ calibration achieving $0.9999\times$ exact FLOPs), a 1st-loop gain selector ($A$, 258 dims) improves the independent table $I$ from $F = 2.076840$ to $I = 2.075924$ bpb ($+0.0441\%$), yet closed-loop execution degrades to $M = 2.085630$ bpb ($-0.4232\%$, 95\% CI $[-0.4618, -0.3816]\%$).
Applying Eq.~\eqref{eq:fimj} reveals $M - I = +0.009706\text{ bpb}$ and $J - F = +0.007500\text{ bpb}$ ($[+0.006954, +0.008030]$): for $R_3$, $(J-F)/(M-I)$ was \textbf{$77.3\%$ (95\% CI $[74.1\%, 80.4\%]$) for probe~$A$ and $79.9\%$ for probe~$G$} (with $80.1\%$ for $C_1$ and $155.7\%$ at budget $1.5$).

\paragraph{Falsification of Curvature and Multi-Scale Feature Expansion (Exp.~073).}
Enriching selector input features cannot rescue closed-loop performance when the underlying KV cache itself shifts under early halting.
Adding directional curvature and residual ratio features ($C_1$ vs.\ $B$) to predict 2nd-loop gain $g_2$ yielded $\Delta r = -0.000146$ (95\% CI $[-0.002464, +0.002055]$) on $R_3$ and dropped correlation from $0.1374$ to $0.1342$ on a history-invariant reference $R$, leading us to formally withdraw curvature attribution.
Adding 3-scale EMA features ($G$ vs.\ $A$) yielded only $\Delta r = +0.003836$ (failing the preregistered $\ge 0.020$ bar) and $+0.0155\text{ pt}$ closed-loop gain (CI $[-0.0068, +0.0382]$ crossing zero), while merely widening the selector MLP from 64 to 128 ($A_{\mathrm{wide}}$) reached $r=0.1637 > G\,(0.1628)$. We therefore halted selector feature engineering.

\begin{figure}[tbp]
    \centering
    \includegraphics[width=\textwidth]{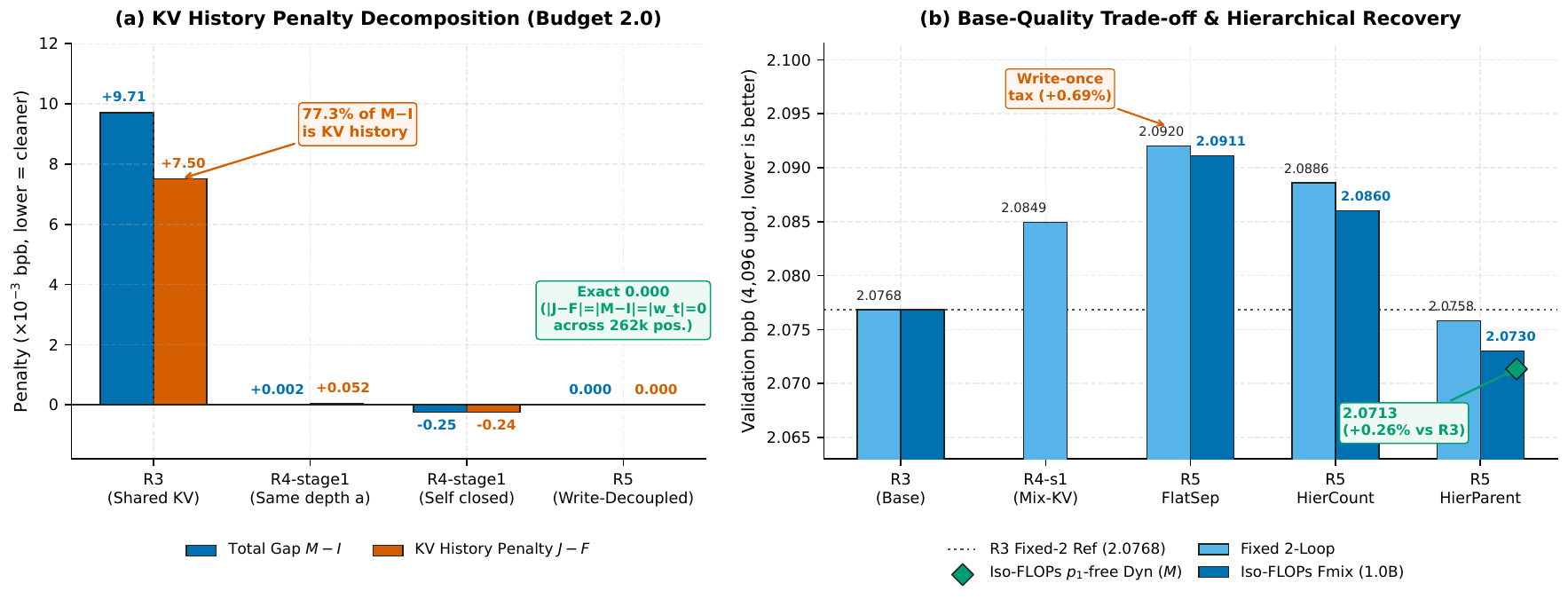}
    \caption{\textbf{From KV-history diagnosis to write-decoupled hierarchical recovery (Exps.~073--076).}
    (a)~At budget 2.0 loops, $(J-F)/(M-I)$ was $77.3\%$ for $R_3$ probe~$A$ ($79.9\%$ for probe~$G$). For $R_4$-stage1, $J - F$ was $+0.000052\text{ bpb}$ on the replayed trajectory and $-0.000237\text{ bpb}$ after reselection, whereas write decoupling ($R_5$) returned zero across all $262{,}299$ positions for fixed sequences and prescribed exits.
    (b)~At equal 4,096 updates (seed~67), naive write decoupling ($R_5$-FlatSep) scored $2.092005\text{ bpb}$ at fixed depth two and $2.091115\text{ bpb}$ for its cost-matched mixture ($-0.6873\%$ vs.\ $R_3$), which top-down hierarchical recursion with parent weight propagation ($R_5$-HierParent) reversed ($+0.18\%$ iso-FLOPs $F_{\mathrm{mix}}$; $+0.26\%$ with $p_1$-free dynamic halting).}
    \label{fig:fimj}
\end{figure}

\paragraph{Empirical Finding 2: Mixed-Depth Training Fixes $J - F$ but Hurts Base Accuracy (Exp.~074).}
Exposing shared layers to stochastic mixed-depth KV caches during training suppresses $J - F$ only by degrading uniform-depth representation quality.
Training $R_4$-stage1 with stochastic published depths $[0.30, 0.45, 0.20, 0.05]$ reduced $J - F$ by $+99.3\%$ (from $+0.007500$ to $+0.000052\text{ bpb}$) under the exact same trajectory $a$, and by $+103.2\%$ ($J - F = -0.000237\text{ bpb}$) in self closed-loop execution, flipping closed-loop gain vs.\ self-$F$ positive ($+0.0344\%$, CI $[+0.0086, +0.0606]\%$).
Accommodating mixed-depth KV entries, however, degraded uniform 2-loop base quality from $2.076840$ to $2.084925\text{ bpb}$ ($+0.3893\%$ worse), leaving $R_4$-stage1 $-0.3548\%$ behind $R_3$'s fixed 2-loop baseline (Figure~\ref{fig:fimj} and Table~\ref{tab:r3r4r5}).

\begin{table}[tbp]
\centering
\caption{\textbf{Evolution from $R_3$ to $R_7$ on Japanese Wikipedia \texttt{dev} (320 articles, $262{,}299$ positions, 4,096 updates, seed~67).} Iso-FLOPs refers to matching $R_3$ fixed 2-loop compute ($1.0B$). All 95\% CIs use 2,000 article-level cluster bootstraps.}
\label{tab:r3r4r5}
\resizebox{\textwidth}{!}{%
\begin{tabular}{@{}lcccccc@{}}
\toprule
Model & Fixed-2 bpb & Iso-FLOPs $F_{\mathrm{mix}}$ & Closed-Loop $M$ & $J-F$ (mbpb) & vs.\ $R_3$ Fixed-2 & 95\% CI \\
\midrule
$R_3$ (Shared KV, Exp.~073) & $2.076840$ & $2.076840$ & $2.085630$ ($A$) & $+7.500$ & $-0.4232\%$ ($M$) & $[-0.46, -0.38]\%$ \\
$R_4$-stage1 (Mix-KV, Exp.~074) & $2.084925$ & $2.084925$ & $2.084208$ ($A$) & $-0.237$ & $-0.3548\%$ ($M$) & $[-0.45, -0.27]\%$ \\
$R_5$-FlatSep (Write-Dec., Exp.~075) & $2.092005$ & $2.091115$ & $2.094569$ ($A$) & $\mathbf{0.000}$ & $-0.6873\%$ ($F_{\mathrm{mix}}$) & --- \\
$R_5$-HierCount (No parent wt.) & $2.088596$ & $2.085987$ & $2.091706$ ($A$) & $\mathbf{0.000}$ & $-0.4404\%$ ($F_{\mathrm{mix}}$) & --- \\
$R_5$-HierRand (Rand.\ bnd., Exp.~076) & $2.084645$ & $2.081422$ & $2.079127$ ($H_0$) & $\mathbf{0.000}$ & $-0.2206\%$ ($F_{\mathrm{mix}}$) & --- \\
$R_5$-HierParent (Rule bnd., Exp.~075) & $2.075825$ & $2.073022$ & $2.080417$ ($A$) & $\mathbf{0.000}$ & $+0.1839\%$ ($F_{\mathrm{mix}}$) & $[+0.08, +0.29]\%$ \\
$R_5$-HierParent + $H_0$ ($p_1$-free, 076) & $2.075825$ & $2.073022$ & $\mathbf{2.071346}$ & $\mathbf{0.000}$ & $\mathbf{+0.2645\%}$ ($M$) & $[+0.16, +0.37]\%$ \\
$R_7$-HNet + $H_0$ (Learned bnd., 079) & $2.075876$ & $2.072934$ & $\mathbf{2.070893}$ & $\mathbf{0.000}$ & $\mathbf{+0.2863\%}$ ($M$) & $[+0.17, +0.40]\%$ \\
\bottomrule
\end{tabular}%
}
\end{table}

\section{Method: The RefractLoop Architecture}
\label{sec:method}

\begin{figure}[tbp]
    \centering
    \includegraphics[width=\textwidth]{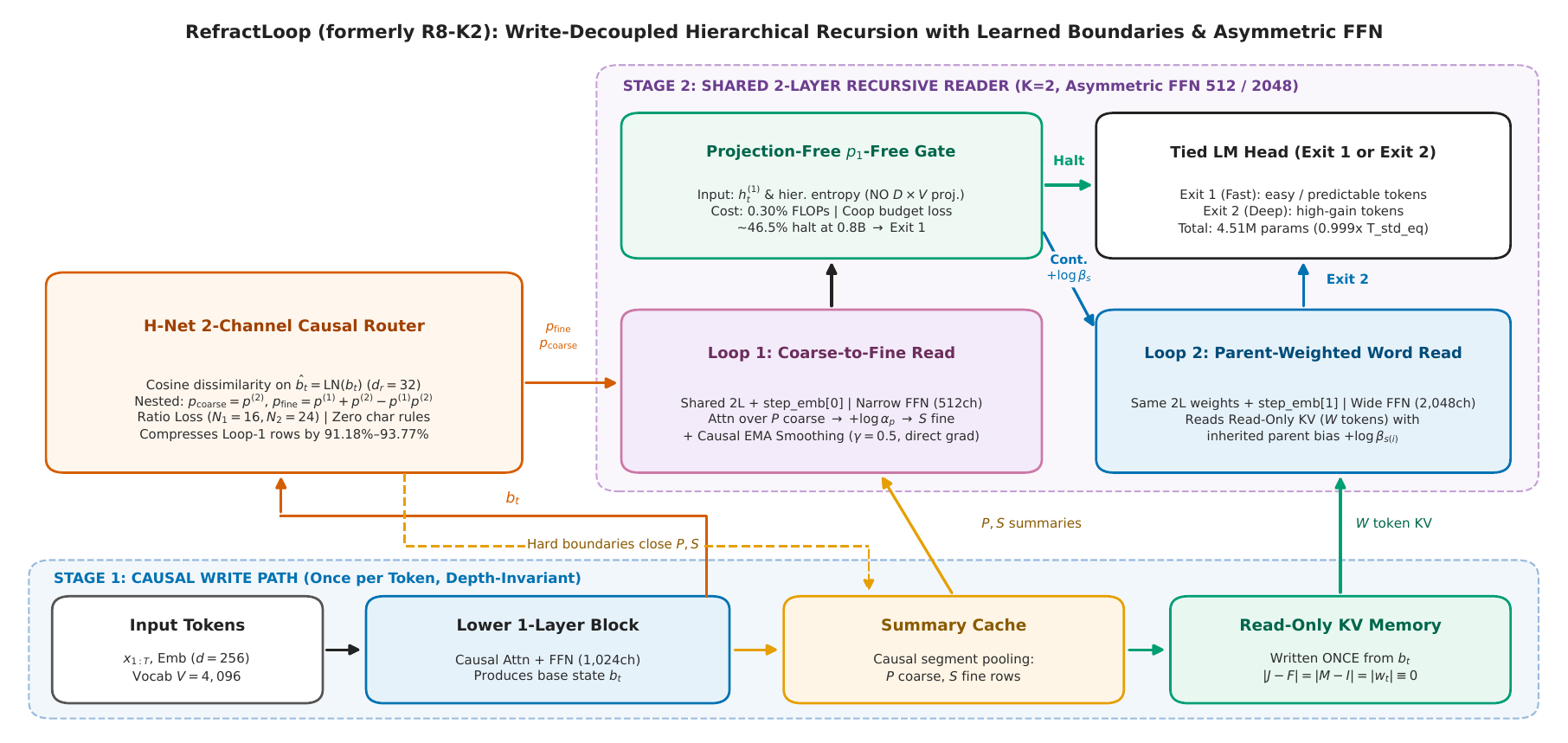}
    \caption{\textbf{The RefractLoop (formerly R8-K2) architecture.} Stage~1 executes once per token to write depth-invariant Read-Only KV memory and causal segment summaries ($P$ coarse, $S$ fine) driven by a 2-channel H-Net router without hand-coded character rules. Stage~2 runs a shared 2-layer recursive reader ($K=2$) with asymmetric FFN widths ($512\text{ch}$ in Loop~1 vs.\ $2{,}048\text{ch}$ in Loop~2 at $4.51\text{M}$; $1{,}024/4{,}096\text{ch}$ at $15.84\text{M}$), parent weight propagation ($+\log \alpha_p \to +\log \beta_s$), and halting without an extra vocabulary projection ($p_1$-free, $0.30\%$ FLOPs).}
    \label{fig:arch}
\end{figure}

Section~\ref{sec:diagnosis} defines two simultaneous requirements for adaptive recursion: KV writes must be decoupled from recursive reads so that $J - F$ vanishes structurally, and the recursive reader must compensate for the write-once representation without costly per-loop vocabulary projections or hand-crafted segmentation rules.
Figure~\ref{fig:arch} illustrates the resulting \textbf{RefractLoop} architecture (formerly \textbf{R8-K2}; base configuration $4{,}511{,}046$ parameters, $d=256$, $V=4{,}096$ tied BPE vocabulary, context length $512$; scaled configuration $15{,}837{,}510$ parameters, $d=512$, context length $1024$ in \S\ref{sec:exp093}), built step by step from five ablation-verified mechanisms.

\subsection{Write-Decoupled Read-Only KV Memory}
\label{sec:write_decouple}
Separating the causal write path from recursive refinement guarantees zero cross-token history corruption on fixed sequences.
A causal lower 1-layer Transformer ($d=256$, FFN $1{,}024\text{ch}$ at $4.51\text{M}$; $d=512$, FFN $2{,}048\text{ch}$ at $15.84\text{M}$) processes each token $x_t$ exactly once to produce a base state $b_t$, which writes the Read-Only KV memory $(K^{\mathrm{mem}}_t, V^{\mathrm{mem}}_t)$ consulted by all subsequent recursive reads.
Because the recursive reader never mutates $(K^{\mathrm{mem}}, V^{\mathrm{mem}})$, the KV history visible to any future position $t' > t$ is invariant to the halting depth $a_t$ chosen at position $t$.
For any fixed token sequence and prescribed exit decisions, RefractLoop's persistent state is strictly independent of read depth, and every isolation audit reported in this paper returned exact zero ($0.000$).

\subsection{Top-Down Hierarchical Recursion with Parent Weight Propagation}
\label{sec:hier_parent}
While flat write-once decoupling ($R_5$-FlatSep) suffers a $-0.6873\%$ write-once accuracy tax ($2.091115$ vs.\ $R_3$'s $2.076840\text{ bpb}$), structuring the shared 2-layer recursive reader as a parent-weighted coarse-to-fine-to-word hierarchy completely reverses that deficit:
\begin{enumerate}
    \item \textbf{Loop~1 (Coarse $\to$ Fine Read):} Tokens are causally pooled into $P$ coarse summaries and $S$ fine summaries ($91.18\%$--$93.77\%$ of Loop-1 attention rows removed across the three domains in clean 3-seed replication, Table~\ref{tab:multidomain}). The first sub-layer attends over the $P$ coarse summaries to obtain attention probabilities $\alpha_p$; the second sub-layer attends over the $S$ fine summaries with an additive parent log-weight bias $+\log \alpha_{p(s)}$, yielding fine weights $\beta_s$.
    \item \textbf{Loop~2 (Fine $\to$ Word Read):} The same shared 2-layer weights (distinguished by learned \texttt{step\_emb}) attend over token-level Read-Only KV entries ($W$ tokens) using inherited parent bias $+\log \beta_{s(i)}$.
\end{enumerate}
When all raw attention logits are zero, the length-normalized hierarchy reduces identically to uniform token weights $1/n$ (verified numerically to $\le 1.49\times 10^{-8}$).
In Exp.~075, holding memory, boundaries, and row counts strictly identical, introducing parent weight propagation ($R_5$-HierParent vs.\ $R_5$-HierCount) improved fixed 2-loop bpb by $+0.6115\%$ ($-0.012771\text{ bpb}$, CI $[+0.5120, +0.7139]\%$) and overturned the write-once tax to outperform $R_3$ by $+0.1839\%$ at iso-FLOPs ($0.9127\times$ FLOPs at fixed 2-loop).

\subsection{Causal Learned Boundaries Without Hand-Coded Character Rules: From \texorpdfstring{$R_{6a}$}{R6a} Failure to \texorpdfstring{$R_7$}{R7}-HNet}
\label{sec:hnet_boundary}
Hierarchical pooling requires segment boundaries that adapt across natural languages and source code without brittle punctuation heuristics.
In Exp.~076, comparing linguistic punctuation/newline boundaries ($R_5$-HierParent) against a causal random-boundary control matched to the empirical segment-length distribution ($R_5$-HierRand) confirmed a genuine semantic segmentation gain ($+0.4231\%$ fixed-2, CI $[+0.3067, +0.5302]\%$), yet exposed a structural failure of character rules on long unpunctuated spans (\texttt{n\_sent\_open >= 64}, $5.00\%$ of \texttt{dev}), where rule boundaries failed to segment and lost to random boundaries by $-0.5043\%$ (CI $[-0.7976, -0.2354]\%$).

\paragraph{Negative Result: Counterfactual 1-Position Boundary Gradients ($R_{6a}$, Exp.~077).}
Exact single-position counterfactual boundary gradients proved unstable due to inverse-propensity variance.
Although our estimator matched FP64 exhaustive $3^4 = 81$ enumeration to $1.092\times 10^{-15}$ across all $3.42\text{M}$ parameters, inverse-probability weighting ($1/q_i \approx 500$) amplified boundary-head gradient norms to $1.514$, causing boundary rates to oscillate, coarse boundaries to collapse to $0.01\%$ under \texttt{argmax}, and shared-layer quality to degrade to $2.100832\text{ bpb}$ ($-0.78\%$ vs.\ random boundaries). We therefore placed $R_{6a}$ on \texttt{HOLD}.

\paragraph{End-to-End Solution: 2-Channel H-Net Routing + Causal EMA Smoothing ($R_7$-HNet, Exp.~079).}
Stable all-position boundary learning without character rules or language IDs is achieved by coupling 2-channel causal cosine dissimilarity with boundary-gated EMA smoothing.
We project normalized base states $\hat{b}_i = \mathrm{LN}(b_i)$ into two independent channels $c \in \{1\text{ (fine)}, 2\text{ (coarse)}\}$ via $q^{(c)}_i = W^{(c)}_q \hat{b}_i, k^{(c)}_i = W^{(c)}_k \hat{b}_i \in \mathbb{R}^{32}$ and compute causal cosine dissimilarity $d^{(c)}_i = \frac{1}{2}(1 - \cos(q^{(c)}_i, k^{(c)}_{i-1}))$:
\begin{equation}
    p^{(c)}_i = \sigma\!\big(\alpha_c d^{(c)}_i + \beta_c + w^{(c)\top}\hat{b}_i\big), \qquad
    p_{\mathrm{coarse},i} = p^{(2)}_i, \qquad
    p_{\mathrm{fine},i} = p^{(1)}_i + p^{(2)}_i - p^{(1)}_i p^{(2)}_i.
\end{equation}
Hard nested thresholds close coarse ($p^{(2)}>0.5$) or fine ($p^{(1)}>0.5$) summaries while preventing fine boundaries from collapsing coarse segments.
Specifically, Loop-1 attention outputs $a^{(u)}_t$ ($u \in \{0\text{ coarse}, 1\text{ fine}\}$) are blended with a causal EMA gated by the prior boundary probability $g_t = p_{\mathrm{eff},t-1}$ ($g_t = 1$ at article start):
\begin{equation}
    s^{(u)}_t = g_t a^{(u)}_t + (1 - g_t) s^{(u)}_{t-1}, \qquad
    \tilde{a}^{(u)}_t = (1 - \gamma) a^{(u)}_t + \gamma s^{(u)}_t \quad (\gamma = 0.5),
\end{equation}
regularized by the H-Net ratio loss $\mathcal{L}_{\mathrm{ratio}} = \lambda_{\mathrm{ratio}} \sum_{h\in\{1,2\}} \frac{N_h}{N_h-1}((N_h-1)F_h G_h + (1-F_h)(1-G_h))$ ($\lambda_{\mathrm{ratio}}=0.05$, $N_1=16, N_2=24$).
$R_7$ maintained well-behaved boundary-head gradient norms ($0.1813$ initially, $0.0098$--$0.0470$ thereafter), achieved $92.94\%$ Loop-1 row reduction ($8.74\%$ fine / $6.07\%$ coarse), and matched Japanese character rules at iso-FLOPs ($2.072934$ vs.\ $2.073022\text{ bpb}$, $+0.4078\%$ over random boundaries).
On long unpunctuated spans (\texttt{n\_sent\_open >= 64}), $R_7$ achieved $+0.2042\%$ $[-0.0876, +0.5232]$ relative to rules and $-0.2992\%$ $[-0.5572, -0.0426]$ relative to random boundaries.

\subsection{Asymmetric FFN (\texorpdfstring{$512/2048$}{512/2048}), Projection-Free \texorpdfstring{$p_1$}{p1}-Free Halting, and Pruning to \texorpdfstring{$K=2$}{K=2}}
\label{sec:asym_k2}
Three compute-allocation refinements complete RefractLoop:
\begin{itemize}
    \item \textbf{Halting Without an Extra Vocabulary Projection ($p_1$-Free Gate, Exp.~076):} Evaluating Loop-1 vocabulary probabilities ($p_1$, requiring an extra $D \times V$ projection) consumed $11.6\%$--$13.6\%$ of total FLOPs and induced closed-loop losses ($-0.35\%$). Conditioning the halting gate solely on Loop-1 hidden states and $O(P+S)$ hierarchical attention entropies ($H_{0,\mathrm{nop1\_hier}}$ or cooperative gate \texttt{coop\_direct}) cut selector overhead from $13.087\%$ to $0.305\%$ FLOPs and turned closed-loop execution significantly positive ($+0.2645\%$ vs.\ $R_3$).
    \item \textbf{Budget-Aware Cooperative Training and Asymmetric FFN (Exps.~078, 080, 082):} In a $2\times 2$ factorial study (Exp.~078, 8,192 updates), cooperative halting training improved $M$ by $+0.4125\%$ over base, whereas word-to-parent requerying had negligible impact ($+0.017\%$ to $-0.023\%$) and was dropped. In Exp.~080, asymmetric FFN widths outperformed 2-stage halting ($1.879624$ vs.\ $1.883591\text{ bpb}$). Combining $R_7$-HNet, write-decoupled parent propagation, and asymmetric FFNs ($512\text{ch}$ in Loop~1 vs.\ $2{,}048\text{ch}$ in Loop~2, verified with $0.000\times 10^0$ Loop-1 leak when mutating the upper $1{,}536\text{ch}$) in Exp.~082 (\texttt{R8-Full}) reached $1.863940\text{ bpb}$ ($+0.8344\%$ over Exp.~080).
    \item \textbf{Frozen 2-Exit vs.\ 4-Exit Audit $\to$ Pruning to $K=2$ (Exp.~083):} Auditing the frozen \texttt{R8-Full} checkpoint showed that \texttt{coop\_direct} selected neither exit~3 nor exit~4 at $0.8B$ or $1.0B$ ($+0.0000\%$ difference vs.\ 2-exit), while at nominal $1.2B$ under the calibrated variant (\texttt{coop\_cal}), the 4-exit model used $1.1592B$ versus $1.0091B$ for the recalibrated 2-exit model (unequal realized costs outside iso-cost comparison, with a $-0.0344\%$ 4-exit reduction rate). Pruning maximum depth to $K=2$ (\textbf{RefractLoop} / \textbf{R8-K2}, $4{,}511{,}046$ parameters) concentrates all recursive capacity on coarse-to-fine Loop~1 and wide-FFN word-level Loop~2.
\end{itemize}

\section{Experimental Setup and Verification Protocol}
\label{sec:setup}

Evaluating a write-decoupled recursive architecture across natural languages, source code, and parameter scales requires strict controls against tokenizer lossiness, n-gram leakage, unequal training FLOPs, and CPU/CUDA implementation drift. Below we specify the datasets, parameter- and FLOPs-matched baselines, and pre-run parity checks governing all experiments in Sections~\ref{sec:results}--\ref{sec:diagnostics}.

\paragraph{Datasets and Decontamination.}
We evaluate across three distinct domains using $V=4{,}096$ byte-level BPE tokenizers ($100.0\%$ lossless byte round-trip) and verified $0/0$ 13-gram overlap between training and evaluation splits:
(1)~\textbf{Japanese Wikipedia} (\texttt{wikimedia/wikipedia}, \texttt{20231101.ja}, shard~0; corrected from the mislabeled ``Japanese News'' in v1): \texttt{train\_main} ($16.78\text{M}$ unique tokens, $33.55\text{M}$ exposed over 8,192 updates), \texttt{train\_sel} ($1.05\text{M}$ tokens), \texttt{dev} (320 articles, $262{,}299$ tokens, $881{,}370$ bytes), and a one-shot \textbf{\texttt{sealed\_test}} (954 articles, $1{,}055{,}502$ tokens, $3{,}418{,}587$ bytes, never touched prior to Exp.~087 and untouched in all v2--v4 work);
(2)~\textbf{English Wikipedia} (\texttt{wikimedia/wikipedia}, CC-BY-SA-3.0/GFDL): $16.78\text{M}$ \texttt{train\_main}, $1.05\text{M}$ \texttt{train\_sel}, \texttt{dev} (162 articles, $262{,}488$ tokens, $786{,}203$ bytes);
(3)~\textbf{Python Source Code} (\texttt{Nan-Do/code-search-net-python}, Apache-2.0): $16.78\text{M}$ \texttt{train\_main}, $1.05\text{M}$ \texttt{train\_sel}, \texttt{dev} (1,017 files, $262{,}146$ tokens, $919{,}742$ bytes). In Exp.~092, \texttt{train\_main} and \texttt{train\_sel} were document-shuffled with fixed seed \texttt{20261218} (reducing adjacent same-repository rate from $97.54\%$ to $4.60\%$ in \texttt{train\_main} and $96.21\%$ to $5.17\%$ in \texttt{train\_sel}) while keeping \texttt{dev} and BPE SHA-256 identical.

\paragraph{Strict Controls and Estimated Training-FLOPs Matching.}
Throughout this paper, training FLOPs are computed as an \textbf{estimate} equal to $3\times$ forward-pass FLOPs (rather than hardware-measured counters).
At $4.51\text{M}$ parameters, we compare \textbf{RefractLoop-Full} ($4{,}511{,}046$ params, trained for 8,192 updates: 4,096 warmup + 4,096 cooperative) against two controls:
\begin{itemize}
    \item \textbf{$T_{\mathrm{std,eq}}$ (16-Layer Non-Recursive Transformer):} Selected without referencing \texttt{dev} loss to match both parameters and inference FLOPs: $D=144, H=3\,(d_h=48), L=16, \text{FFN}=560$, $4{,}506{,}912$ params ($0.9991\times$ RefractLoop), $0.9975\times B$ inference FLOPs on Japanese \texttt{dev}. We evaluate both equal updates ($8{,}192$ upd) and \textbf{estimated training-FLOPs-matched updates} (\texttt{T\_std\_eq\_match}). In v1 Exps.~084/086/087, \texttt{T\_std\_eq\_match} used $9{,}734$ updates ($1.359\text{ PFLOPs}$ estimated). In Exps.~091--092, domain-specific estimated training FLOPs ($3\times$ forward FLOPs from each domain's \texttt{train\_main} mean length and summary counts) yield $9{,}894$ updates on Japanese Wikipedia ($1.3496\text{ PF}$ est.), $9{,}913$ on English Wikipedia ($1.3493\text{ PF}$ est.), and $10{,}335$ on shuffled Python ($1.3269\text{ PF}$ est.).
    \item \textbf{RefractLoop-RandEMA:} Identical $4{,}511{,}046$-parameter architecture and causal EMA smoothing, with content-independent causal random boundaries matched to the target boundary regime.
\end{itemize}
For the $15.84\text{M}$ ($\text{ctx}=1024$) extrapolation in \S\ref{sec:exp093}, \texttt{RefractLoop-Full} ($15{,}837{,}510$ params) is paired with 16-layer $T_{\mathrm{std,eq}}$ ($15{,}796{,}800$ params, $0.99743\times$) at 9,381 estimated training-FLOPs-matched updates ($4.509\text{ PF}$ est.).

\paragraph{STEP~0 Parity Gates and Statistical Protocol.}
Exp.~084 verified CPU vs.\ CUDA training parity at $T=64$ across three updates and RefractLoop-Full at $T=512$ for one update. In Exp.~085, maximum absolute logit differences between PyTorch FP32 and standalone C++20/CUDA were $1.574\times10^{-5}$ for RefractLoop and $3.576\times10^{-5}$ for the Transformer, and every arm losslessly decoded all $2{,}429$ tokens in a three-article integer-CDF arithmetic-coding check. Quality confidence intervals resample articles ($2{,}000$ cluster bootstraps), and throughput intervals use paired conversations.
For 3-seed aggregated intervals, per-article losses are averaged across the three seeds prior to article-level cluster resampling ($2{,}000$ bootstraps); these intervals therefore quantify article-sampling uncertainty for the fixed 3-seed ensemble rather than fresh-split retraining variance or cross-corpus transfer.
For $0.8B$ dynamic halting, we pair comparison against static self-$F_{\mathrm{mix}}$ with a \textbf{cross-article same-stratum swap test} (swapping halting decisions across articles matched on Loop-1 entropy, history length, and cost bin) to verify content-dependent routing.
For \texttt{sealed\_test}, all weights, selectors, and \texttt{dev}-calibrated $\lambda$ prices were frozen in a SHA-256 manifest prior to opening, with zero recalibration permitted.

\section{Main Results}
\label{sec:results}

With the architecture and audit protocol fixed, we evaluate whether RefractLoop outperforms parameter- and estimated-training-FLOPs-matched non-recursive Transformers and static mixtures, and how its behavior scales across domains and model sizes. We strictly separate the \textbf{full-budget operating point (nominal $1.0B$)} from the \textbf{reduced-budget dynamic regime (nominal $0.8B$, $20\%$ below the nominal $1.0B$ reference unit)}.

\subsection{Japanese Wikipedia \texorpdfstring{\texttt{dev}}{dev} (Exp.~084) and One-Shot \texorpdfstring{\texttt{sealed\_test}}{sealed\_test} (Exp.~087)}
\label{sec:ja_results}

RefractLoop transfers all quality and dynamic-routing advantages cleanly from \texttt{dev} to the locked $1.06\text{M}$-token \texttt{sealed\_test} without recalibrating halting thresholds.
Table~\ref{tab:main_ja} and Figure~\ref{fig:pareto}(a) summarize the 3-seed (\texttt{67/68/69}) Japanese Wikipedia \texttt{dev} suite (Exp.~084, with exact realized \texttt{dev} FLOPs corrected in v2) alongside the one-shot \texttt{sealed\_test} (Exp.~087, 954 articles, $1{,}055{,}502$ tokens).

\begin{table}[tbp]
\centering
\caption{\textbf{Japanese Wikipedia v1 suite ($4.51\text{M}$, $\text{ctx}=512$): 3-seed \texttt{dev} (Exp.~084, 320 articles, with v2-corrected realized FLOPs) and one-shot \texttt{sealed\_test} (Exp.~087, seed~67, 954 articles, $1{,}055{,}502$ tokens, frozen \texttt{dev} $\lambda$, zero recalibration).} Memory-isolation checks passed on \texttt{dev} for seeds 67--69 and on \texttt{sealed\_test} for seed 67 ($|J-F|=|M-I|=|w_t|=0.000\times 10^0$). Clean serialized-init 3-seed results (Exp.~091) appear in Table~\ref{tab:multidomain}.}
\label{tab:main_ja}
\footnotesize
\resizebox{\textwidth}{!}{%
\begin{tabular}{@{}lcccccc@{}}
\toprule
\multirow{2}{*}{Model / Mode} & \multirow{2}{*}{Budget} & \multicolumn{2}{c}{JA Wiki \texttt{dev} (Exp.~084, 3-Seed)} & \multicolumn{3}{c}{JA Wiki \texttt{sealed\_test} (Exp.~087, s67)} \\
\cmidrule(lr){3-4} \cmidrule(lr){5-7}
 & & Realized FLOPs & bpb & Realized FLOPs & bpb & L1/L2 Ratio \\
\midrule
$T_{\mathrm{std,eq}}$ (8,192 upd)$^\ddagger$ & $1.0B$ & $0.9975B$ & $1.922000$ & $1.0000B$ & $2.007593$ & --- \\
$T_{\mathrm{std,eq,match}}$ (9,734 upd, est.\ iso-train) & $1.0B$ & $0.9975B$ & $1.869543^*$ & $1.0000B$ & $1.949133$ & --- \\
RefractLoop-RandEMA (Fixed-2) & $1.0B$ & $1.0148B$ & $1.851456$ & $1.014B$ & $1.936461$ & $0\% / 100\%$ \\
\textbf{RefractLoop-Full (Fixed-2)} & $1.0B$ & $1.0142B$ & $\mathbf{1.846915}$ & $1.0133B$ & $\mathbf{1.930388}$ & $0\% / 100\%$ \\
RefractLoop-Full (\texttt{coop\_cal}) & $1.0B$ & $0.9708B$ & $1.847579$ & $0.969B$ & $1.930891$ & $10.1\% / 89.9\%$ \\
RefractLoop-Full (\texttt{coop\_direct}) & $1.0B$ & $0.8955B$ & $1.849764$ & $0.893B$ & $1.932807$ & $26.5\% / 73.5\%$ \\
\midrule
RefractLoop-Full Self-$F_{\mathrm{mix}}$ (Static) & $0.8B$ & $0.8000B$ & $1.884568$ & $0.8000B$ & $1.968484$ & --- \\
Self-$F_{\mathrm{mix}}$ (matched to direct) & $0.8B$ & --- & --- & $0.7970B$ & $1.969012$ & --- \\
RefractLoop-RandEMA (\texttt{coop\_direct}) & $0.8B$ & $0.8000B$ & $1.862566$ & $0.796B$ & $1.948925$ & $47.3\% / 52.7\%$ \\
\textbf{RefractLoop-Full (\texttt{coop\_direct})} & $0.8B$ & $0.7999B$ & $\mathbf{1.857429}$ & $0.7970B$ & $\mathbf{1.940250}$ & $46.9\% / 53.1\%$ \\
RefractLoop-Full ($H_{0,\mathrm{nop1\_hier}}$) & $0.8B$ & $0.8000B$ & $1.858766$ & $0.794B$ & $1.942331$ & $47.6\% / 52.4\%$ \\
\bottomrule
\multicolumn{7}{@{}p{0.96\textwidth}@{}}{\scriptsize $^*$Seed 67 only for Exp.~084 \texttt{dev} estimated iso-train-FLOPs control ($1.849599$ for RefractLoop-Full Fixed-2 on seed 67); full 3-seed controls with serialized initialization appear in Table~\ref{tab:multidomain}. $^\ddagger$In Exp.~084, seed~67 experienced a concurrent CPU RNG initialization race (audited in Exp.~090A; see \S\ref{sec:cross_domain}), yielding $T_{\mathrm{std,eq}}$ seed-67 \texttt{dev} bpb $1.929972$ vs.\ deterministic serial $1.905065$. In v2, the JA \texttt{dev} realized FLOPs column corrects nominal $1.000B/0.800B$ placeholders from v1 to measured 3-seed means ($0.9708B$, $0.8955B$, $0.7999B$).}
\end{tabular}%
}
\end{table}

\paragraph{Performance on \texttt{sealed\_test} at $1.0B$ and $0.8B$.}
On the one-shot Japanese Wikipedia \texttt{sealed\_test} (Exp.~087), Fixed-2 ($1.930388\text{ bpb}$ at $1.0133B$) outperforms $T_{\mathrm{std,eq}}$ by $+3.8457\%$ ($[+3.6215, +4.0642]\%$), $T_{\mathrm{std,eq,match}}$ by $+0.9617\%$ ($[+0.7431, +1.1755]\%$), and \texttt{RandEMA} by $+0.3136\%$ ($[+0.1969, +0.4511]\%$), removing $91.95\%$ of Loop-1 rows ($9.91\%$ fine, $5.83\%$ coarse).
At $0.8B$ ($0.7970B$ realized, $46.9\%$ halting after Loop~1), \texttt{coop\_direct} ($1.940250\text{ bpb}$) beats matched-cost $F_{\mathrm{mix}}$ by $+1.4608\%$ ($[+1.3645, +1.5885]\%$; $+1.4343\%$ vs.\ nominal $0.8B$), retains $+1.1516\%$ ($[+1.0568, +1.2714]\%$) under cross-article same-stratum swaps, and outperforms full-$1.0B$ $T_{\mathrm{std,eq,match}}$ ($1.949133\text{ bpb}$) by $+0.4557\%$ ($[+0.2082, +0.6824]\%$).

\subsection{Clean 3-Domain \texorpdfstring{$\times$}{x} 3-Seed Replication and Methodological Corrections (Exps.~090A, 091, 092)}
\label{sec:cross_domain}

Post-v1 audits uncovered and eliminated two subtle training-pipeline artifacts, yielding a fully serialized, document-shuffled 3-domain $\times$ 3-seed replication:
\begin{enumerate}
    \item \textbf{Concurrent Initialization RNG Race on Seed~67 (Exp.~090A):} In v1 Exp.~084, launching \texttt{RefractLoop-Full} (GPU~0) and \texttt{T\_std\_eq} (GPU~1) simultaneously at $t=0$ inside a 2-thread \texttt{ThreadPoolExecutor} caused both models to reset and draw from the shared PyTorch global CPU RNG concurrently. A 5-trial CPU audit confirmed that serialized \texttt{T\_std\_eq} (seed~67) reproducibly yields a single weight hash and step-0 loss $12.001041\text{ bits}$ (matching Exp.~083 to $0.000000$), whereas concurrent initialization produced 5 distinct hashes ($99.8\%$ parameters shifted) with step-0 losses $12.012$--$12.070\text{ bits}$ ($12.084182$ in Exp.~084; seeds 68 and 69 did not overlap and matched serial initialization within $3\times 10^{-6}\text{ bits}$). In Exps.~091, 092, and 093, all models are initialized serially on the main thread before GPU worker dispatch.
    \item \textbf{Unshuffled Python Training Corpus (Exps.~091 $\to$ 092):} In v1 Exp.~086 and initial Exp.~091, Python \texttt{train\_main} was ordered by repository hash (adjacent same-repository rate $97.54\%$). Under constant learning rate ($3\times 10^{-4}$), sequential batch traversal hit a low-entropy repository band at steps $10{,}240$--$10{,}335$ (\texttt{train CE} plunging from $5.45$ to $0.85$--$0.90$), causing $T_{\mathrm{std,eq,match}}$ at $10{,}335$ updates to spike temporarily to $1.547$--$1.597\text{ bpb}$ (while Japanese and English Wikipedia logs remained stationary through their \texttt{match\_steps}: $5.15$--$5.22$ and $6.41$--$6.45$). In Exp.~092, document-shuffling Python \texttt{train\_main} and \texttt{train\_sel} (adjacent same-repository rate $4.60\%$) eliminated the tail spike (\texttt{train CE} $3.06$--$3.10$ at step $10{,}335$) and established a clean 3-seed Python benchmark.
\end{enumerate}

\begin{figure}[tbp]
    \centering
    \includegraphics[width=\textwidth]{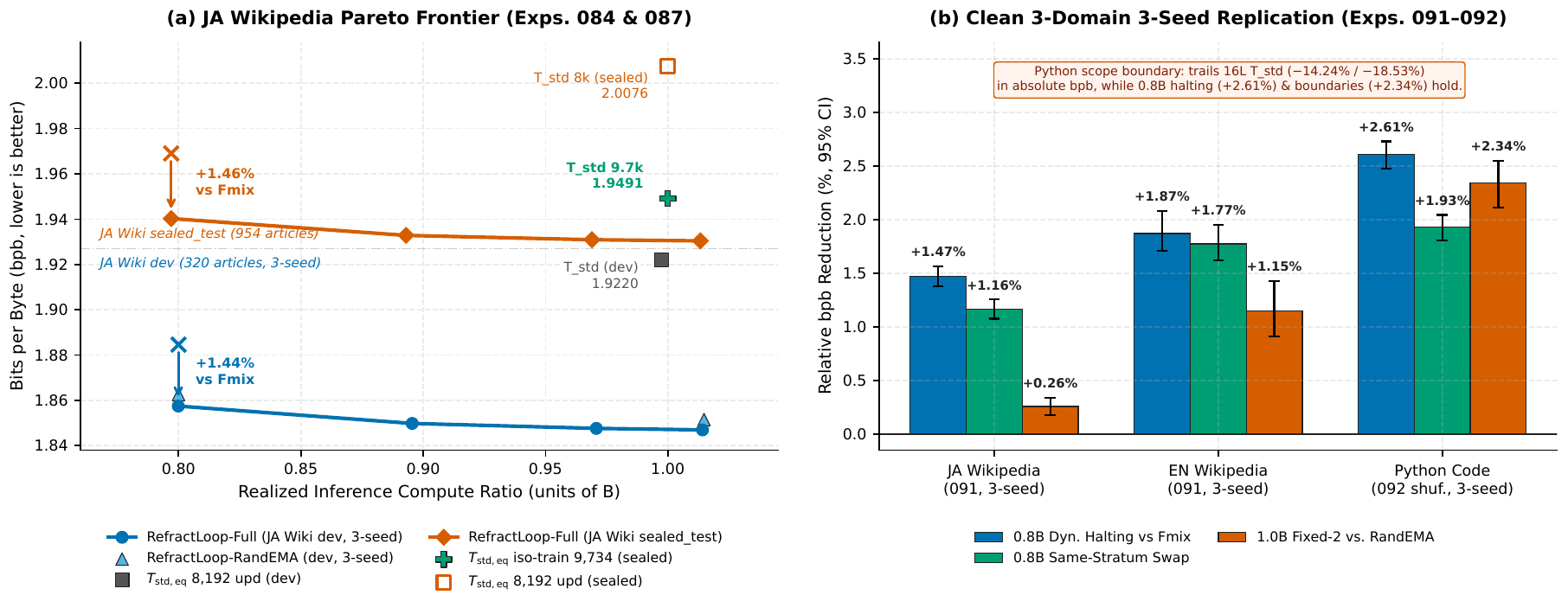}
    \caption{\textbf{Compute--quality frontier and clean 3-domain 3-seed replication at $4.51\text{M}$, $\text{ctx}=512$ (Exps.~084, 087, 091, 092).}
    (a)~Compute--quality comparison on Japanese Wikipedia \texttt{dev} (Exp.~084, v2-corrected realized FLOPs) and the one-shot 954-article \texttt{sealed\_test} (Exp.~087, seed~67, frozen \texttt{dev} $\lambda$).
    (b)~Clean serialized-init 3-seed (\texttt{67/68/69}) replication across Japanese Wikipedia (Exp.~091), English Wikipedia (Exp.~091), and document-shuffled Python code (Exp.~092). Across all three domains, $0.8B$ dynamic routing beats static mixtures ($+1.47\%$ to $+2.61\%$, 3/3 seeds), same-stratum swaps remain positive ($+1.16\%$ to $+1.93\%$, 3/3), and learned H-Net boundaries beat \texttt{RandEMA} ($+0.26\%$ to $+2.34\%$), while Python defines a clear applicability boundary against the 16-layer Transformer ($-14.24\%$ / $-18.53\%$).}
    \label{fig:pareto}
\end{figure}

\begin{table}[tbp]
\centering
\caption{\textbf{Clean 3-domain $\times$ 3-seed replication at $4.51\text{M}$, $\text{ctx}=512$ (\texttt{dev}, seeds 67/68/69, serialized initialization, domain-specific estimated training-FLOPs-matched baselines).} Japanese and English Wikipedia are from Exp.~091; document-shuffled Python is from Exp.~092. Positive percentages indicate RefractLoop-Full superiority; bold marks 3-seed mean 95\% CI lower bound $>0$; ``(3/3)'' denotes every individual seed CI $>0$.}
\label{tab:multidomain}
\resizebox{\textwidth}{!}{%
\begin{tabular}{@{}lccc@{}}
\toprule
Metric / Comparison (3-Seed Mean) & JA Wikipedia (Exp.~091) & EN Wikipedia (Exp.~091) & Python Shuf.\ (Exp.~092) \\
\midrule
Domain-Matched $T_{\mathrm{std,eq,match}}$ Updates (est.) & $9{,}894$ ($0.99999\times$) & $9{,}913$ ($1.00000\times$) & $10{,}335$ ($1.00001\times$) \\
Loop-1 Row Reduction ($1-(P+S)/(2W)$) & $93.77\%$ & $91.18\%$ & $91.89\%$ \\
Memory Isolation ($|J-F|, |M-I|, |w_t|$, 6/6) & $0.000 / 0.000 / 0.000$ & $0.000 / 0.000 / 0.000$ & $0.000 / 0.000 / 0.000$ \\
\midrule
$1.0B$ RefractLoop-Full Fixed-2 (bpb, FLOPs) & $1.8464$ ($1.014B$) & $2.1291$ ($1.013B$) & $1.2928$ ($1.027B$) \\
$1.0B$ $T_{\mathrm{std,eq}}$ 8,192 upd (bpb) & $1.9138$ ($0.998B$) & $2.2263$ ($1.002B$) & $1.1317$ ($0.972B$) \\
$1.0B$ $T_{\mathrm{std,eq,match}}$ est.\ iso-train (bpb) & $1.8543$ ($0.998B$) & $2.1350$ ($1.002B$) & $1.0907$ ($0.972B$) \\
$1.0B$ vs.\ $T_{\mathrm{std,eq}}$ (8,192 upd) & $\mathbf{+3.52\%}$ $[+3.33, +3.73]$ (3/3) & $\mathbf{+4.37\%}$ $[+4.00, +4.70]$ (3/3) & $-14.24\%$ $[-15.23, -13.38]$ \\
$1.0B$ vs.\ $T_{\mathrm{std,eq,match}}$ (est.\ iso-train) & $\mathbf{+0.43\%}$ $[+0.21, +0.64]$ & $+0.27\%$ $[-0.29, +0.84]$ & $-18.53\%$ $[-19.61, -17.58]$ \\
$1.0B$ Fixed-2 vs.\ RandEMA & $\mathbf{+0.26\%}$ $[+0.18, +0.34]$ & $\mathbf{+1.15\%}$ $[+0.91, +1.43]$ (3/3) & $\mathbf{+2.34\%}$ $[+2.11, +2.55]$ (3/3) \\
\midrule
$0.8B$ RefractLoop-Full \texttt{coop\_direct} (bpb) & $1.8580$ ($0.800B$) & $2.1412$ ($0.800B$) & $1.3128$ ($0.800B$) \\
$0.8B$ Dyn.\ Halting vs.\ Self-$F_{\mathrm{mix}}$ & $\mathbf{+1.47\%}$ $[+1.38, +1.57]$ (3/3) & $\mathbf{+1.87\%}$ $[+1.71, +2.08]$ (3/3) & $\mathbf{+2.61\%}$ $[+2.48, +2.73]$ (3/3) \\
$0.8B$ Cross-Article Same-Stratum Swap & $\mathbf{+1.16\%}$ $[+1.08, +1.25]$ (3/3) & $\mathbf{+1.77\%}$ $[+1.62, +1.95]$ (3/3) & $\mathbf{+1.93\%}$ $[+1.81, +2.04]$ (3/3) \\
\bottomrule
\multicolumn{4}{@{}p{1.0\textwidth}@{}}{\scriptsize Realized 3-seed mean costs in JA/EN/Python order: Fixed-2 $1.0137B/1.0125B/1.0265B$; $T_{\mathrm{std,eq}}$ $0.9975B/1.0024B/0.9724B$; $0.8B$ \texttt{coop\_direct} $0.7999B/0.7995B/0.8000B$; static $F_{\mathrm{mix}}$ $0.8000B$ across all three domains. Individual-seed Fixed-2 vs.\ $T_{\mathrm{std,eq,match}}$ on JA: $-0.60\%$ (s67), $+0.72\%$ (s68), $+1.16\%$ (s69); on EN: $-1.17\%$ (s67), $+1.04\%$ (s68), $+0.94\%$ (s69).}
\end{tabular}%
}
\end{table}

\paragraph{Summary of Clean 3-Domain 3-Seed Results ($4.51\text{M}$, $\text{ctx}=512$).}
Table~\ref{tab:multidomain} and Figure~\ref{fig:pareto}(b) separate natural-language performance from source-code applicability limits:
\begin{itemize}
    \item \textbf{Japanese and English Wikipedia (Exp.~091):} Across all 3 seeds, RefractLoop-Full Fixed-2 removes $93.77\%$ (JA) and $91.18\%$ (EN) of Loop-1 rows with exact $0.000$ memory-isolation error, beats equal-update $T_{\mathrm{std,eq}}$ by $+3.52\%$ (JA, 3/3) and $+4.37\%$ (EN, 3/3), and outperforms \texttt{RandEMA} by $+0.26\%$ (JA) and $+1.15\%$ (EN, 3/3). Against estimated training-FLOPs-matched $T_{\mathrm{std,eq,match}}$, RefractLoop-Full leads by $+0.43\%$ $[+0.21, +0.64]$ on JA and $+0.27\%$ $[-0.29, +0.84]$ on EN (seed~67 favors $T_{\mathrm{std,eq,match}}$ while seeds 68 and 69 favor RefractLoop-Full in both languages). At $0.8B$, dynamic routing beats static $F_{\mathrm{mix}}$ by $+1.47\%$ (JA, 3/3) and $+1.87\%$ (EN, 3/3), confirmed by positive same-stratum swap gains ($+1.16\%$ JA, $+1.77\%$ EN, 3/3).
    \item \textbf{Document-Shuffled Python Source Code (Exp.~092):} Shuffling improves every model (RefractLoop-Full Fixed-2 drops from $1.4204$ to $1.2928\text{ bpb}$; $T_{\mathrm{std,eq}}$ 8,192 upd drops from $1.3951$ to $1.1317\text{ bpb}$; $T_{\mathrm{std,eq,match}}$ reaches $1.0907\text{ bpb}$). RefractLoop's internal mechanisms operate strongly on Python---Loop-1 row reduction is $91.89\%$, learned boundaries beat \texttt{RandEMA} by $+2.34\%$ (3/3), and $0.8B$ dynamic routing beats $F_{\mathrm{mix}}$ by $+2.61\%$ (3/3; $+1.93\%$ same-stratum swap)---yet in absolute bpb RefractLoop trails the 16-layer non-recursive Transformer by $-14.24\%$ at equal updates and $-18.53\%$ at matched estimated training FLOPs. Section~\ref{sec:diag_python} pinpoints the syntactic origins of this gap.
\end{itemize}

\FloatBarrier
\subsection{Scale and Context-Length Extrapolation: \texorpdfstring{$15.84\text{M}$}{15.84M}, \texorpdfstring{$\text{ctx}=1024$}{ctx=1024} Formal 3-Seed Study (Exp.~093)}
\label{sec:exp093}

Doubling both hidden width and context length widens RefractLoop's margin over the 16-layer non-recursive Transformer across all three seeds while exposing a scale-dependent shift in boundary learning.
On Japanese Wikipedia \texttt{dev} (320 articles, \texttt{sealed\_test} untouched) across three serialized-init seeds (\texttt{67/68/69}), we compared \texttt{RefractLoop-Full} ($15{,}837{,}510$ params, $3.511\times$ of $4.51\text{M}$; $D=512, H=8\,(d_h=64), L_{\max}=1024, V=4{,}096$ tied BPE; lower 1-layer FFN $2{,}048\text{ch}$, shared 2-layer asymmetric FFN $1{,}024/4{,}096\text{ch}$, trained 8,192 updates: 4,096 warmup + 4,096 cooperative, $33.55\text{M}$ tokens exposed) against parameter-matched 16-layer $T_{\mathrm{std,eq}}$ ($15{,}796{,}800$ params, $0.99743\times$; $L=16, D=288, H=6\,(d_h=48), \text{FFN}=1{,}008, L_{\max}=1024$) trained to 9,381 updates ($T_{\mathrm{std,eq,match}}$) to match \textbf{estimated} training FLOPs ($3\times$ forward-pass FLOPs, $\approx 4.509\text{ PFLOPs}$ estimated; not hardware-measured FLOPs).

Here, the inference cost unit $B$ is defined specifically at the $15.84\text{M}$ / $\text{ctx}=1024$ scale as the fixed two-loop shared-KV baseline cost (distinct from the $4.51\text{M}$ / $\text{ctx}=512$ unit $B$ in Tables~\ref{tab:main_ja} and~\ref{tab:multidomain}).
All six memory-isolation negative controls (3 seeds $\times$ 2 models, \texttt{Full} and \texttt{RandEMA}) returned $|J-F|=|M-I|=|w_t|=0.000\times 10^0$ (6/6 PASS), confirming loss consistency on fixed token sequences with prescribed exit decisions (without extending to 3-seed validation of free generation or wall-clock speed).
Loop-1 row reduction averaged $91.83\%$ for \texttt{Full} (s67 $91.75\%$, s68 $91.49\%$, s69 $92.25\%$) and $90.46\%$ for \texttt{RandEMA}.

\begin{table}[htbp]
\centering
\caption{\textbf{Formal 3-seed scale and context-length extrapolation at $15.84\text{M}$ parameters, $\text{ctx}=1024$ (Exp.~093, Japanese Wikipedia \texttt{dev}, 320 articles, seeds 67/68/69).} Nominal $0.8B$ denotes $20\%$ below the nominal $1.0B$ reference unit (realized $0.799974B$ matches static self-$F_{\mathrm{mix}}$ expected $0.800000B$ and uses $\approx 18.41\%$ fewer inference FLOPs than $T_{\mathrm{std,eq,match}}$ at $0.9805B$; wall-clock speed appears in Table~\ref{tab:exp093_speed}). Aggregated 95\% CIs use 2,000 article-level cluster bootstraps after averaging per-article losses across the three seeds; retraining variance and cross-corpus generalization are untested. Training FLOPs are estimated as $3\times$ forward FLOPs.}
\label{tab:exp093_main}
\footnotesize
\resizebox{\textwidth}{!}{%
\begin{tabular}{@{}lcccccc@{}}
\toprule
Category / Comparison & Realized Cost & 3-Seed Mean bpb & s67 & s68 & s69 & 3-Seed Agg.\ [95\% CI] \\
\midrule
\multicolumn{7}{@{}l}{\textit{Primary comparisons (3/3 individual seed 95\% CIs $>0$)}} \\
\textbf{Full Fixed-2} vs.\ $T_{\mathrm{std,eq,match}}$ (9,381, est.) & $1.0179B$ vs.\ $0.9805B$ & $1.773958$ vs.\ $1.801858$ & $+2.1262\%$ & $+1.1213\%$ & $+1.3950\%$ & $\mathbf{+1.5484\%}$ $[+1.3260, +1.7709]^*$ \\
\textbf{Full $0.8B$ \texttt{coop\_direct}} vs.\ Self-$F_{\mathrm{mix}}$ & $0.799974B$ vs.\ $0.800000B^\dagger$ & $1.783550$ vs.\ $1.809516$ & $+1.3843\%$ & $+1.3914\%$ & $+1.5291\%$ & $\mathbf{+1.4350\%}$ $[+1.3615, +1.5206]$ \\
\textbf{Full $0.8B$ \texttt{coop\_direct}} vs.\ $1.0B$ $T_{\mathrm{std,eq,match}}$ & $0.799974B$ vs.\ $0.9805B$ & $1.783550$ vs.\ $1.801858$ & $+1.6052\%$ & $+0.5554\%$ & $+0.8850\%$ & $\mathbf{+1.0160\%}$ $[+0.7861, +1.2419]$ \\
\midrule
\multicolumn{7}{@{}l}{\textit{Secondary comparisons (content-dependent routing \& learned vs.\ random boundaries)}} \\
Full $0.8B$ \texttt{coop\_direct} vs.\ Same-Stratum Swap & $0.799974B$ & $1.783550$ vs.\ swap & $+1.0932\%$ & $+1.0000\%$ & $+1.1520\%$ & $\mathbf{+1.0817\%}$ $[+1.0150, +1.1592]$ \\
Full Fixed-2 vs.\ RandEMA Fixed-2 (2nd exit) & $1.0179B$ vs.\ $1.0184B$ & $1.773958$ vs.\ $1.766822$ & $-0.5512\%$ & $+0.2262\%$ & $-0.8958\%$ & $-0.4039\%$ $[-0.4926, -0.3181]$ \\
Full Fixed-1 vs.\ RandEMA Fixed-1 (1st exit) & $0.5019B$ vs.\ $0.5025B$ & $1.858167$ vs.\ $1.845122$ & $-0.8032\%$ & $+0.3558\%$ & $-1.6964\%$ & $-0.7070\%$ $[-0.7939, -0.6186]$ \\
Full $0.8B$ \texttt{coop\_direct} vs.\ RandEMA $0.8B$ & $0.799974B$ vs.\ $0.8000B$ & $1.783550$ vs.\ $1.776726$ & $-0.5254\%$ & $+0.2989\%$ & $-0.9366\%$ & $-0.3841\%$ $[-0.4759, -0.2917]$ \\
\midrule
\multicolumn{7}{@{}l}{\textit{Reference only (equal-update 8,192 comparison; point estimates only)$^\ddagger$}} \\
Full Fixed-2 vs.\ $T_{\mathrm{std,eq}}$ (8,192 upd, re-run) & $1.0179B$ vs.\ $0.9805B$ & $1.773958$ vs.\ $1.842859$ & $+3.9239\%$ & $+3.6592\%$ & $+3.6335\%$ & $+3.7388\%$ (prior: $+3.9724\%$) \\
\bottomrule
\multicolumn{7}{@{}p{0.98\textwidth}@{}}{\scriptsize $^*$Restricting to seeds 68--69 only yields $+1.2581\%$ for Full Fixed-2 vs.\ $T_{\mathrm{std,eq,match}}$. $^\dagger$Expected FLOPs for static $F_{\mathrm{mix}}$. $^\ddagger$Because the original seed-67 8,192-update $T_{\mathrm{std,eq}}$ checkpoint had been pruned prior to 3-seed aggregation, seed-67 8,192-update $T_{\mathrm{std,eq}}$ was re-run separately from the same initial weights (yielding $1.841179$ vs.\ prior $1.854628\text{ bpb}$; 3-seed mean $+3.7388\%$ vs.\ prior $+3.9724\%$). We report equal-update 8,192 strictly as a reference point estimate and do not connect this separate re-run to the 9,381-update trajectory.}
\end{tabular}%
}
\end{table}

\paragraph{Primary Margins, Reference Caveat, and \texttt{Full} vs.\ \texttt{RandEMA} Reversal.}
Table~\ref{tab:exp093_main} highlights three empirical findings:
\begin{enumerate}
    \item \textbf{All Three Primary Comparisons Succeed Across 3/3 Seeds:} \texttt{Full Fixed-2} ($1.773958\text{ bpb}$, $1.0179B$) beats estimated training-FLOPs-matched $T_{\mathrm{std,eq,match}}$ ($1.801858\text{ bpb}$, $0.9805B$, 9,381 upd) by $\mathbf{+1.5484\%}$ $[+1.3260, +1.7709]$ (seeds 68--69 only: $+1.2581\%$). At the nominal $0.8B$ budget ($20\%$ below the nominal $1.0B$ reference unit; realized inference FLOPs $0.799974B$, matching static self-$F_{\mathrm{mix}}$ expected $0.800000B$ and representing an $18.41\%$ inference-FLOPs reduction relative to $T_{\mathrm{std,eq,match}}$ at $0.9805B$), \texttt{Full 0.8B coop\_direct} ($1.783550\text{ bpb}$) beats static self-$F_{\mathrm{mix}}$ ($1.809516\text{ bpb}$) by $\mathbf{+1.4350\%}$ $[+1.3615, +1.5206]$ (same-stratum swap $+1.0817\%$) and beats $1.0B$ $T_{\mathrm{std,eq,match}}$ by $\mathbf{+1.0160\%}$ $[+0.7861, +1.2419]$.
    \item \textbf{Equal-Update (8,192) Reference Point Estimate:} Because the original seed-67 8,192-update $T_{\mathrm{std,eq}}$ checkpoint had been pruned prior to 3-seed aggregation and was re-run separately from identical initial weights, the equal-update comparison is reported strictly as a reference point estimate (re-run adopted $+3.7388\%$, prior value $+3.9724\%$) without a bootstrap interval and without linking the re-run to the 9,381-update trajectory.
    \item \textbf{Negative Result (\texttt{Full} vs.\ \texttt{RandEMA} Reversal at $15.84\text{M}$):} Unlike the $4.51\text{M}$ runs, at $15.84\text{M}$ / $\text{ctx}=1024$ the learned-boundary model \texttt{Full} trailed \texttt{RandEMA} in the 3-seed aggregate: at the 2nd exit (\texttt{Fixed-2}), s67 $-0.5512\%$, s68 $+0.2262\%$, s69 $-0.8958\%$, aggregate $\mathbf{-0.4039\%}$ $[-0.4926, -0.3181]$; at the 1st exit (\texttt{Fixed-1}), aggregate $\mathbf{-0.7070\%}$ $[-0.7939, -0.6186]$; and at $0.8B$, $-0.3841\%$. Because hidden width and context length were doubled simultaneously and the sign varies across seeds while favoring \texttt{RandEMA} in aggregate, which factor caused the reversal remains undetermined; we do not claim consistent learned-boundary superiority at this scale or attribute the margin over $T_{\mathrm{std,eq,match}}$ to a single isolated sub-component.
\end{enumerate}

\paragraph{Standalone Wall-Clock Speed and Continuous Halting at $15.84\text{M}$ ($\text{ctx}=1024$, Seed~67).}
Table~\ref{tab:exp093_speed} reports standalone C++20/CUDA single-conversation ($B=1$) throughput on one exclusive Tesla~P40 for the Exp.~093 seed-67 checkpoints (STEP~0 engine parity vs.\ PyTorch FP32: max logit diff $1.72\times 10^{-5}$ for RefractLoop, $2.19\times 10^{-5}$ for $T_{\mathrm{std,eq}}$, $0.000\times 10^0$ fast-vs-full prefill diff; 60 inputs with 6-order alternation for prefill + 128-token free generation, and 10 conversations for 1,024-token teacher-forced decode).
Doubling context length to $1{,}024$ tokens expanded the prefill $p_{05}$ speedup of \texttt{Dyn08B} over $T_{\mathrm{std,eq,match}}$ to $\mathbf{4.001\times}$ ($36{,}663 \to 146{,}688\text{ tok/s}$).
On 128-token free generation after 1,024-token prefill, \texttt{Dyn08B} reached $\mathbf{1.291\times}$ $[1.285, 1.292]$ vs.\ $T_{\mathrm{std,eq,match}}$ ($\mathbf{0.993\times}$ $[0.988, 0.995]$ vs.\ \texttt{Fixed-2}, $11.2\%$ L1 halting), while on 1,024-token teacher-forced natural text, dynamic halting delivered $\mathbf{1.114\times}$ $p_{05}$ speedup over \texttt{Fixed-2} ($1{,}868.5$ vs.\ $1{,}677.5\text{ tok/s}$, $36.4\%$ L1 halting).
Moreover, on continuous single-article $512+128$-token free generation without context resets (32 \texttt{dev} articles), the L1 halting rate recovered to $\mathbf{44.12\%}$ (matching the $42.82\%$ natural-text continuation control and nearly doubling the $22.92\%$ rate at $4.51\text{M}$ in Exp.~090C), although greedy 8-gram repetition remained high ($72.42\%$ vs.\ $73.09\%$ at $4.51\text{M}$).

\begin{table}[tbp]
\centering
\caption{\textbf{Standalone Tesla P40 single-conversation ($B=1$) wall-clock throughput at $15.84\text{M}$, $\text{ctx}=1024$ (Exp.~093, seed~67 only).} Prefill 1,024 + 128-token free generation uses 60 inputs with 6-order alternation; 1,024-token teacher-forced decode uses 10 conversations ($512$ prefill + $1{,}024$ decode). Continuous $512+128$ free-generation L1 halting rate (32 \texttt{dev} articles, no reset): $44.12\%$ (up from $22.92\%$ at $4.51\text{M}$).}
\label{tab:exp093_speed}
\footnotesize
\resizebox{\textwidth}{!}{%
\begin{tabular}{@{}lccccc@{}}
\toprule
\multirow{2}{*}{Model (Exp.~093 s67)} & Prefill 1,024 $p_{05}$ & Free Decode 128 $p_{05}$ & Free 128 vs.\ Fixed-2 & Forced Decode 1,024 $p_{05}$ & Forced L1 Halt \\
 & (tok/s, vs.\ $T_{\mathrm{std}}$) & (tok/s, vs.\ $T_{\mathrm{std}}$) & ($p_{05}$ ratio) & (tok/s, vs.\ Fixed-2) & (1,024t) \\
\midrule
$T_{\mathrm{std,eq,match}}$ (9,381) & $36{,}663$ ($1.000\times$) & $1{,}393.5$ ($1.000\times$) & --- & $1{,}205.9$ (---) & $0.0\%$ \\
RefractLoop-Fixed2 & $146{,}000$ ($3.982\times$) & $\mathbf{1{,}811.3}$ ($1.300\times$) & $1.000\times$ & $1{,}677.5$ ($1.000\times$) & $0.0\%$ \\
RefractLoop-Dyn08B & $\mathbf{146{,}688}$ ($\mathbf{4.001\times}$) & $1{,}799.0$ ($\mathbf{1.291\times}$) & $\mathbf{0.993\times}$ $[0.988, 0.995]$ & $\mathbf{1{,}868.5}$ ($\mathbf{1.114\times}$) & $36.4\%$ \\
\bottomrule
\end{tabular}%
}
\end{table}

\subsection{Ablations and Frozen Diagnostic Controls}
\label{sec:ablations}
Controlled ablations across the $4.51\text{M}$ development sequence isolate each component's effect:
(i)~\textbf{Parent weight propagation} (Exp.~075): $+0.6115\%$ fixed-2 bpb over count-only hierarchy ($R_5$-HierParent vs.\ $R_5$-HierCount);
(ii)~\textbf{Causal EMA smoothing} (Exp.~083 frozen-weight intervention on a trained checkpoint): enabling EMA lowered fixed-depth bpb by $0.2786\%$ relative to disabling EMA ($+4{,}588\text{ bits}$ at fixed-2; $+0.2828\%$ at $1.0B$ \texttt{coop\_direct}, zero boundary changes);
(iii)~\textbf{Halting without an extra vocabulary projection} ($p_1$-free selector, Exp.~076): cuts selector FLOPs from $13.087\%$ to $0.305\%$, flipping $-0.354\%$ closed-loop loss into $+0.081\%$ gain vs.\ $F_{\mathrm{mix}}$;
(iv)~\textbf{Direct cooperative routing vs.\ $H_0$ with asymmetric FFNs} (Exp.~082): \texttt{R8-Full} with direct routing reduced bpb by $0.9945\%$ relative to \texttt{R8-Base} with $H_0$ under identical asymmetric FFNs.

\section{Wall-Clock Single-Conversation Speed on Tesla P40 at \texorpdfstring{$4.51\text{M}$}{4.51M} (Exp.~085)}
\label{sec:speed}

Theoretical FLOPs savings do not automatically yield wall-clock speedups under memory-bandwidth-bound single-conversation ($B=1$) execution, where kernel launch overhead and KV memory traffic often dominate arithmetic. In this section, we benchmark RefractLoop against $T_{\mathrm{std,eq,match}}$ in a custom C++20/CUDA single-kernel engine on an exclusive Tesla~P40 and separate architectural throughput gains from dynamic-halting gains.

We implemented a standalone C++20/CUDA inference engine (\texttt{nvcc -std=c++20 -O3 -arch=sm\_61}) executing a single Cooperative Launch per token ($60\text{ blocks} \times 128\text{ threads}$) on an exclusive Tesla~P40 (1531~MHz boost, host \texttt{load1} $1.11 \to 1.37$).
All three arms ($T_{\mathrm{std,eq,match}}$, RefractLoop-Fixed2, RefractLoop-Dyn08B, using the Exp.~084 seed-67 checkpoints) passed STEP~0 parity against PyTorch FP32 (max logit diff $1.57\times 10^{-5}$ for RefractLoop, $192/192$ greedy free-generation token match, $1728/1728$ boundary and halting-path match, $0.000\times 10^0$ write-decoupled prefill optimization diff, and $3/3$ articles / $2{,}429/2{,}429$ tokens $100.0\%$ exact integer-CDF arithmetic decompression).

\begin{figure}[tbp]
    \centering
    \includegraphics[width=\textwidth]{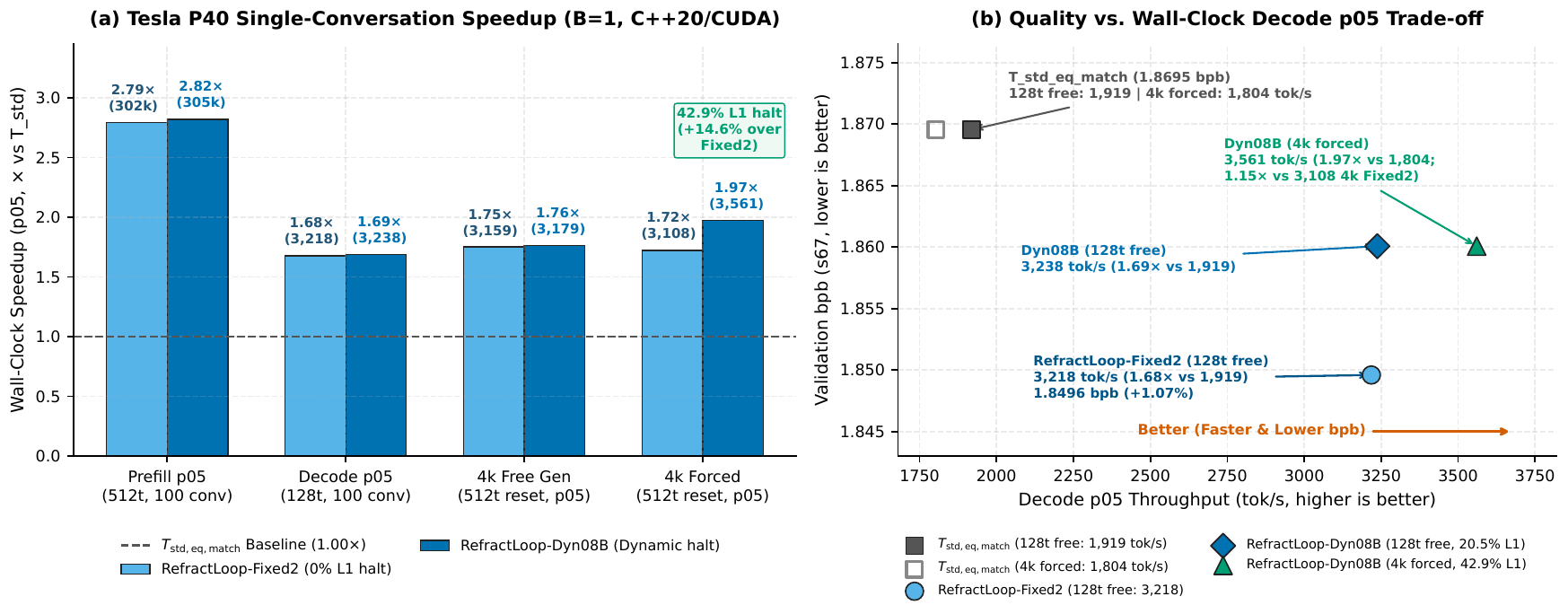}
    \caption{\textbf{Tesla P40 single-conversation ($B=1$) wall-clock speedup and quality--speed trade-off at $4.51\text{M}$, $\text{ctx}=512$ (Exp.~085).}
    (a)~On one Tesla P40, Dyn08B achieved $2.8195\times$ prefill and $1.6871\times$ 128-token greedy decode throughput at the fifth percentile versus $T_{\mathrm{std,eq,match}}$. For 4,000-token runs with 512-token resets, the ratio of mean per-conversation fifth-percentile throughputs was $1.7625\times$ for greedy generation and $1.9742\times$ for teacher forcing.
    (b)~Seed-67 \texttt{dev} bpb versus decode $p_{05}$ throughput, plotting the 128-token free-generation baseline ($1{,}919\text{ tok/s}$) and 4,000-token teacher-forced baseline ($1{,}804\text{ tok/s}$) separately without connecting distinct denominators ($3{,}561\text{ tok/s}$ is $1.97\times$ vs.\ $1{,}804$ 4k-forced $T_{\mathrm{std,eq,match}}$ and $1.15\times$ vs.\ $3{,}108$ 4k-forced Fixed-2).}
    \label{fig:p40}
\end{figure}

Table~\ref{tab:p40_speed} and Figure~\ref{fig:p40} report external-clock alternating baseline/candidate (ABBA/BAAB) measurements (100 conversations $\times$ 512-token prefill + 128-token greedy free generation) alongside 4,000-token runs with 512-token context resets (10 conversations, mean per-conversation 1-second sliding-window $p_{05}$ throughput at 10~ms steps; continuous 4,000-token context was not measured).

\begin{table}[tbp]
\centering
\caption{\textbf{Tesla P40 single-conversation ($B=1$) wall-clock throughput at $4.51\text{M}$, $\text{ctx}=512$ (Exp.~085, C++20/CUDA Cooperative Launch).} Slow-side $p_{05}$ ratios are relative to estimated training-FLOPs-matched $T_{\mathrm{std,eq,match}}$ with 2,000-resample paired-conversation 95\% CIs. The 4,000-token runs reset context every 512 tokens.}
\label{tab:p40_speed}
\resizebox{\textwidth}{!}{%
\begin{tabular}{@{}lccccccc@{}}
\toprule
\multirow{2}{*}{Model (Exp.~084 s67)} & \texttt{dev} & Prefill $p_{05}$ & Decode $p_{05}$ & 4k Free 1s-$p_{05}$ & 4k Forced 1s-$p_{05}$ & L1 Halt & Max Gap \\
 & bpb & (tok/s, $\times$) & (128t, tok/s, $\times$) & (tok/s, $\times$) & (tok/s, $\times$) & (128f / 4kf / 4kfrc) & (4k free / forced, ms) \\
\midrule
$T_{\mathrm{std,eq,match}}$ & $1.8695$ & $108{,}068$ ($1.00\times$) & $1{,}919$ ($1.00\times$) & $1{,}804$ ($1.00\times$) & $1{,}804$ ($1.00\times$) & --- & $1.150 / 0.637$ \\
RefractLoop-Fixed2 & $\mathbf{1.8496}$ & $302{,}045$ ($2.79\times$) & $3{,}218$ ($1.68\times$) & $3{,}159$ ($1.75\times$) & $3{,}108$ ($1.72\times$) & $0\% / 0\% / 0\%$ & $1.022 / 0.369$ \\
RefractLoop-Dyn08B & $1.8601$ & $\mathbf{304{,}698}$ ($\mathbf{2.82\times}$) & $\mathbf{3{,}238}$ ($\mathbf{1.69\times}$) & $\mathbf{3{,}179}$ ($\mathbf{1.76\times}$) & $\mathbf{3{,}561}$ ($\mathbf{1.97\times}$) & $20.52\% / 5.78\% / 42.93\%$ & $0.375 / 0.502$ \\
\bottomrule
\end{tabular}%
}
\end{table}

\paragraph{Separating Architectural Speedup from Dynamic-Halting Speedup.}
Write decoupling and compact layer depth accelerate inference even before dynamic early exiting engages.
RefractLoop-Fixed2 alone delivers $2.79\times$ prefill ($302.0\text{k tok/s}$) and $1.68\times$--$1.75\times$ decode $p_{05}$ ($3{,}159$--$3{,}218\text{ tok/s}$) over 16-layer $T_{\mathrm{std,eq,match}}$, reflecting its 1-layer write path and compressed $P+S$ Loop-1 summaries ($6.2$--$45.3$ active rows).
Relative to Fixed2, Dyn08B adds $1.0060\times$ $[1.0041, 1.0140]$ on 128-token greedy decoding, $1.0062\times$ $[0.9941, 1.0221]$ on 4,000-token greedy decoding, and $1.1457\times$ $[1.1354, 1.1551]$ on 4,000-token teacher forcing. Because the 4,000-token greedy interval spans parity ($5.78\%$ vs.\ $42.93\%$ halting), Section~\ref{sec:diag_freegen} examines this free-generation vs.\ teacher-forcing halting gap via fixed-sequence replay and post-hoc stratification.

\section{Frozen-Weight Intervention and Post-Hoc Diagnostic Analyses (Exps.~090B, 090C, 092)}
\label{sec:diagnostics}

The benchmark results in Sections~\ref{sec:results}--\ref{sec:speed} raise three mechanistic questions: does additive parent log-bias ever over-constrain Loop-2 token attention, does the Loop-1 halting difference during 4,000-token greedy free generation at $4.51\text{M}$ reflect an inference-path discrepancy or sequence characteristics, and how is RefractLoop's bpb deficit against a 16-layer Transformer distributed across Python syntax? Without retraining weights, we address these questions using a frozen-weight parent-bias intervention (Exp.~090B), a fixed-sequence replay and stratification audit (Exp.~090C), and a single-seed per-position loss breakdown (Exp.~092).

\subsection{Parent-Bias Causal Intervention (Exp.~090B)}
\label{sec:diag_parent_bias}
Within frozen-weight interventions on trained checkpoints, parent log-weights actively rescue fine-grained token attention precisely where word-level scores diverge most from coarse context, refuting the over-constraint hypothesis across all three domains.
To test whether Loop-2 final-block parent bias $+\lambda b_j$ ($b_j = \log\beta_{s(j)} - \log n_{s(j)}$) penalizes positions where word-level attention disagrees with coarse parent weights, we intervened directly on frozen seed-67 checkpoints across all three \texttt{dev} sets without retraining (STEP~0 sanity checks passed to $<10^{-7}\text{ bpb}$ vs.\ published values and $1.07\times 10^{-14}$ FP64 single-segment invariance):
\begin{itemize}
    \item \textbf{Uniform $\lambda$ Attenuation Monotonically Degrades All Three Domains:} Scaling Loop-2 final-block parent bias from $\lambda = 1.0 \to 0.5 \to 0.0$ worsened bpb monotonically in every domain (95\% CIs strictly excluding zero): at $\lambda = 0.0$, relative bpb degraded by $\mathbf{-0.440\%}$ ($+0.008145\text{ bpb}$) on Japanese Wikipedia, $\mathbf{-0.993\%}$ ($+0.021099$) on English Wikipedia, and $\mathbf{-1.458\%}$ ($+0.020981$) on Python. Retaining length normalization $-\log n_{s(j)}$ while removing only $\log\beta_{s(j)}$ (Condition~B) produced nearly identical losses ($-0.444\%$, $-1.109\%$, $-1.500\%$), isolating parent probability $\log\beta_{s(j)}$ as the active causal signal.
    \item \textbf{High-$D_t$ Adaptive Attenuation Fails With Opposite Sign:} Defining token-level divergence $D_t$ as the Jensen--Shannon divergence ($\mathrm{JS}_2$) between pre-bias Loop-2 first-block word attention and parent weights $\beta_h$, 2-fold document-level out-of-fold (OOF) adaptive attenuation of top-$D_t$ positions worsened bpb significantly more than uniform $\lambda=1.0$, matched-rate random attenuation (20-seed mean: JA $+0.000241$, EN $+0.000165$, Python $+0.000217\text{ bpb}$), late-position attenuation, and longest-segment attenuation.
    \item \textbf{Quintile Mechanism ($6.0$--$11.7\times$ Stronger Compensation at Q5):} Stratifying multi-segment tokens into $D_t$ quintiles (Q1 lowest to Q5 highest), zeroing parent bias ($\lambda = 0$) caused monotonically larger loss increases from Q1 to Q5: $-0.00596 \to -0.06950\text{ bits}$ on JA ($\mathbf{11.7\times}$), $-0.01914 \to -0.11437$ on EN ($\mathbf{6.0\times}$), and $-0.01528 \to -0.13861$ on Python ($\mathbf{9.1\times}$). High-$D_t$ positions are not over-constrained; parent weights compensate where raw word-level attention misses broader segment relevance.
\end{itemize}

\subsection{Free-Generation vs.\ Teacher-Forcing Halting Audit (Exp.~090C)}
\label{sec:diag_freegen}
Replaying the free-generated token sequences through the fixed-sequence execution path confirms zero discrepancy between the two CUDA code paths, while documenting strong co-occurrence between low Loop-1 halting and greedy n-gram repetition.
Feeding the exact 40,000-step token sequence produced by \texttt{free\_gen} into the \texttt{fixed\_seq} teacher-forcing path on the same P40 binary established three empirical facts:
\begin{itemize}
    \item \textbf{Zero Replay Discrepancy Across Code Paths ($0/40{,}000$):} Across all 10 conversations $\times$ 4,000 tokens ($40{,}000$ steps), halting decisions (\texttt{do\_loop2}), boundary closures, active $P+S$ row counts, argmax token IDs, EMA states, and 4,096-way logits matched with \textbf{$0/40{,}000$ mismatches and $0.000\times 10^0$ maximum absolute difference}. Thus, holding the input sequence fixed eliminates the halting difference identically; the $5.78\%$ vs.\ $42.93\%$ gap reflects differences between the free-generated and natural-text token sequences rather than an inference-kernel discrepancy.
    \item \textbf{Co-Occurrence of Low Halting and High Greedy Repetition:} Comparing 4,000-token greedy free generation against natural-text teacher forcing at $4.51\text{M}$ parameters, Loop-1 halting rates were $5.78\%$ vs.\ $42.93\%$ while 8-gram repetition rates were $\mathbf{97.34\%}$ vs.\ $1.24\%$ (same-token repetition $73.02\%$ vs.\ $1.51\%$). On these repetitive sequences, boundary closures dropped ($11.42\% \to 5.30\%$) and median hierarchical entropies \texttt{ent\_p}/\texttt{ent\_s} fell to $0.000\text{ bits}$ (median $P+S = 2.0$), an out-of-distribution (OOD) state in which the natural-text-trained halting gate output elevated predicted Loop-2 gain ($0.4871$ vs.\ $0.2773$ against mean threshold $0.2089$). Because free generation alters lexical diversity and context structure alongside repetition, the isolated causal share of repetition alone is not separately identified.
    \item \textbf{Continuous vs.\ Reset Comparisons and Post-Hoc Stratification:} Across 32 long \texttt{dev} articles ($\ge 640$ tokens), Loop-1 halting on continuous \texttt{256+128} runs without context resets was $48.27\%$ under natural-text teacher forcing versus $22.92\%$ under greedy free generation ($-25.35\text{ pp}$ difference); comparing continuous \texttt{256+128} (no reset) against \texttt{512+128} (with a 512-token reset, which also changes preceding context length) differed by $-3.08\text{ pp}$ on teacher forcing and $-2.83\text{ pp}$ on free generation. Stratifying generated positions within continuous \texttt{256+128} free generation by 8-gram repetition status yielded $39.18\%$ Loop-1 halting on non-repetitive positions (\texttt{rep8=False}) versus $15.65\%$ on repetitive positions (\texttt{rep8=True}), and scaling to $15.84\text{M}$ ($\text{ctx}=1024$, \S\ref{sec:exp093}) raised continuous $512+128$ free-generation halting to $44.12\%$.
\end{itemize}

\subsection{Single-Seed Python Loss-Gap Decomposition (Exp.~092)}
\label{sec:diag_python}
Whereas Table~\ref{tab:multidomain} reports 3-seed shuffled Python performance ($-14.24\%$ at equal updates and $-18.53\%$ vs.\ $T_{\mathrm{std,eq,match}}$, alongside $+2.34\%$ Fixed-2 vs.\ \texttt{RandEMA} and $+2.61\%$ $0.8B$ dynamic halting vs.\ $F_{\mathrm{mix}}$), we separately examined where the per-position loss gap $\Delta\ell_t = \ell_{\mathrm{Full}}(t) - \ell_{T_{\mathrm{std}}}(t)$ concentrates on \textbf{single seed~67 only} against estimated training-FLOPs-matched $T_{\mathrm{std,eq,match}}$ (1,017 \texttt{dev} files, $262{,}146$ tokens; Fixed-2 $1.296881$ vs.\ $T_{\mathrm{std,eq,match}}$ $1.088701$, overall seed-67 $\Delta\text{bpb} = +0.2082$, 95\% CI $[+0.1959, +0.2215]$). Table~\ref{tab:py_decomp} partitions this seed-67 deficit independently along separate syntactic axes (note that shares sum to $100\%$ within each individual axis, whereas buckets across different axes---such as reappearing identifiers and \texttt{indent >= 2}---overlap on the same tokens and are not additive):

\begin{table}[htbp]
\centering
\caption{\textbf{Single-seed Python loss-gap decomposition (Exp.~092, clean shuffled seed~67 only, RefractLoop-Full Fixed-2 vs.\ estimated training-FLOPs-matched $T_{\mathrm{std,eq,match}}$, overall seed-67 $\Delta\text{bpb}=+0.2082$ $[+0.1959, +0.2215]$; 3-seed aggregate metrics appear in Table~\ref{tab:multidomain}).} Positive $\Delta\text{bpb}$ indicates RefractLoop trails $T_{\mathrm{std,eq,match}}$. Gap Share \% sums to $100\%$ within each individual axis; shares across separate axes overlap and cannot be summed.}
\label{tab:py_decomp}
\footnotesize
\begin{tabular}{@{}llcccc@{}}
\toprule
Axis & Bucket & Token \% & Byte \% & Mean $\Delta\text{bpb}$ [95\% CI] & Gap Share \% \\
\midrule
\multirow{5}{*}{Identifier Distance}
 & Non-identifier & $72.86\%$ & $73.64\%$ & $+0.1654$ $[+0.153, +0.179]$ & $58.51\%$ \\
 & First-seen identifier & $13.53\%$ & $12.71\%$ & $+0.1178$ $[+0.106, +0.128]$ & $7.19\%$ \\
 & Reappearing: near (1--16) & $4.50\%$ & $4.53\%$ & $\mathbf{+0.4450}$ $[+0.413, +0.477]$ & $9.69\%$ \\
 & Reappearing: mid (17--64) & $5.51\%$ & $5.48\%$ & $\mathbf{+0.5671}$ $[+0.528, +0.609]$ & $14.93\%$ \\
 & Reappearing: far (65+) & $3.61\%$ & $3.64\%$ & $\mathbf{+0.5528}$ $[+0.508, +0.598]$ & $9.68\%$ \\
\midrule
\multirow{4}{*}{Indent Depth}
 & \texttt{indent = 0} & $6.36\%$ & $5.56\%$ & $+0.0364$ $[+0.028, +0.046]$ & $0.97\%$ \\
 & \texttt{indent = 1} & $14.36\%$ & $12.20\%$ & $+0.2874$ $[+0.242, +0.342]$ & $16.84\%$ \\
 & \texttt{indent = 2} & $37.55\%$ & $38.12\%$ & $+0.1840$ $[+0.171, +0.195]$ & $33.69\%$ \\
 & \texttt{indent >= 3} & $41.73\%$ & $44.12\%$ & $+0.2288$ $[+0.214, +0.246]$ & $48.49\%$ \\
\midrule
\multirow{4}{*}{Bracket Depth \texttt{()[]\{\}}}
 & \texttt{depth = 0} & $72.34\%$ & $76.57\%$ & $+0.1774$ $[+0.166, +0.191]$ & $65.25\%$ \\
 & \texttt{depth = 1} & $23.58\%$ & $20.16\%$ & $+0.2966$ $[+0.276, +0.315]$ & $28.72\%$ \\
 & \texttt{depth = 2} & $3.34\%$ & $2.69\%$ & $+0.3880$ $[+0.339, +0.445]$ & $5.01\%$ \\
 & \texttt{depth >= 3} & $0.73\%$ & $0.58\%$ & $+0.3658$ $[+0.275, +0.468]$ & $1.02\%$ \\
\bottomrule
\end{tabular}
\end{table}

(1)~Within the identifier-distance partition, \textbf{reappearing identifiers} ($13.62\%$ of tokens and $13.65\%$ of bytes across near/mid/far distances) contribute $\mathbf{34.30\%}$ of the seed-67 bpb deficit---more than $2.5\times$ their byte share---with mean per-byte deficits of $\mathbf{+0.4450 / +0.5671 / +0.5528\text{ bpb}}$ ($\mathbf{3.8\text{--}4.8\times}$ the $+0.1178\text{ bpb}$ gap on first-seen identifiers);
(2)~within the indentation partition, \textbf{deep indentation} (\texttt{indent >= 2}) accounts for $\mathbf{82.18\%}$ of the seed-67 deficit ($33.69\% + 48.49\%$) across $\mathbf{82.24\%}$ of bytes ($38.12\% + 44.12\%$, $79.28\%$ of tokens)---roughly proportional to its byte volume---whereas top-level code (\texttt{indent = 0}, $5.56\%$ of bytes) trails by only $+0.0364\text{ bpb}$ ($0.97\%$ share); and
(3)~within the bracket-depth partition on seed~67, mean per-byte deficits are $+0.1774\text{ bpb}$ at \texttt{depth = 0}, $+0.2966\text{ bpb}$ at \texttt{depth = 1}, $+0.3880\text{ bpb}$ at \texttt{depth = 2}, and $+0.3658\text{ bpb}$ at \texttt{depth >= 3} ($\approx 2.19\times$ and $2.06\times$ per byte relative to \texttt{depth = 0}, or $\approx 1.66\times$ and $1.55\times$ per token estimated from gap-to-token share ratios, without monotonic growth beyond \texttt{depth = 2}).
Whether multi-hop copying mechanisms or a deeper write path explain and mitigate the elevated per-byte deficit on reappearing identifiers and nested expressions remains an open hypothesis for future experiments.

\FloatBarrier
\section{Limitations and Bridge to Variational Sequence Dynamics}
\label{sec:limitations}

The positive replications and negative diagnostics in Sections~\ref{sec:results}--\ref{sec:diagnostics} establish concrete scope boundaries for RefractLoop and motivate the theoretical transition to Paper~3 (\emph{Staton}~\citep{singul3staton2026}):
\begin{enumerate}
    \item \textbf{Scale, Context Length, and Generalization Scope:} Formal 3-seed replications cover $4.51\text{M}$ ($\text{ctx}=512$, three domains) and $15.84\text{M}$ ($\text{ctx}=1024$, Japanese Wikipedia \texttt{dev} only), supplemented by an exploratory single-seed $96.70\text{M}$ check in Appendix~\ref{app:exp094}. Retraining across fresh corpus splits, single-checkpoint cross-domain transfer, 3-seed validation of free generation and wall-clock throughput, and estimated training-FLOPs-matched evaluation at $100\text{M}+$ scale remain untested.
    \item \textbf{Seed-Dependent Boundary Behavior at $15.84\text{M}$:} While \texttt{RefractLoop-Full} outperformed \texttt{RandEMA} in all three domains at $4.51\text{M}$, it trailed \texttt{RandEMA} in the 3-seed aggregate at $15.84\text{M}$ / $\text{ctx}=1024$ ($-0.4039\%$ at Fixed-2; $-0.7070\%$ at Fixed-1; mixed sign across seeds). Because width and context length were doubled simultaneously, separating their individual effects on learned H-Net boundaries requires dedicated ablation.
    \item \textbf{Applicability Boundary on Source Code:} On 3-seed document-shuffled Python (Exp.~092), RefractLoop trailed the 16-layer non-recursive baseline ($-14.24\%$ at equal updates; $-18.53\%$ at 10,335 updates). In the single-seed (seed~67) loss breakdown ($+0.2082\text{ bpb}$), reappearing identifiers contributed $34.30\%$ of the loss gap on $13.65\%$ of bytes ($3.8$--$4.8\times$ the per-byte gap of first-seen identifiers), while \texttt{indent >= 2} accounted for $82.18\%$ of the loss gap across $82.24\%$ of bytes (roughly proportional to byte share across overlapping axes). Testing whether hybrid designs with a deeper write path or dedicated copying mechanisms narrow this gap is an untested hypothesis for future work.
    \item \textbf{Free-Generation Halting Co-Occurring With Greedy Repetition:} Exp.~090C confirmed exact $0/40{,}000$ parity when replaying free-generated sequences through the fixed-sequence path at $4.51\text{M}$, while documenting that low Loop-1 halting ($5.78\%$ vs.\ $42.93\%$) co-occurred with $97.34\%$ greedy 8-gram repetition (vs.\ $1.24\%$ on natural text). Scaling to $15.84\text{M}$ ($\text{ctx}=1024$, Exp.~093) raised continuous $512+128$ free-generation halting to $44.12\%$ while greedy 8-gram repetition remained high ($72.42\%$), leaving repetition-controlled sampling and OOD-aware halting calibration for future study.
    \item \textbf{Long Unpunctuated Spans and Soft Parent Weights (Bridge to Paper~3):} On long open spans (\texttt{n\_sent\_open >= 64}, $5\%$ of \texttt{dev}, Exp.~079), $R_7$ achieved $+0.2042\%$ $[-0.0876, +0.5232]$ versus rules and $-0.2992\%$ $[-0.5572, -0.0426]$ versus random boundaries. More broadly, RefractLoop still assembles Softmax attention, parent log-biases ($+\log \alpha_p \to +\log \beta_s$), boundary routers, and halting gates as separate differentiable modules whose soft weights never reach exact algebraic zero in Loop~2. In Paper~3 (\emph{Staton}~\citep{singul3staton2026}), we ask whether attention, sparse selection, contractive iteration, and memory quotienting can instead be derived as constrained limits of a single free-energy functional---yielding exact zero-distortion Cauchy--Schwarz parent-ball block skipping, box-constrained piecewise-quadratic Schur delegation, and local-effort shift detection.
\end{enumerate}

\section{Conclusion}
\label{sec:conclusion}

Isolating KV-history corruption ($J - F$) via our exact four-way decomposition ($R_3$: $(J-F)/(M-I)$ of $77.3\%$ for probe~$A$ and $79.9\%$ for probe~$G$) explains why shared-KV adaptive-depth Transformers lose their predicted gains in closed-loop generation.
\textbf{RefractLoop} (formerly \textbf{R8-K2}) eliminates this cross-token history corruption on fixed sequences by decoupling read-only KV writes to a single causal lower layer, while overcoming the write-once accuracy tax through top-down parent-weighted hierarchical recursion ($+\log \alpha_p \to +\log \beta_s$), rule-free 2-channel H-Net boundaries with causal EMA smoothing, asymmetric FFNs, and vocabulary-projection-free ($p_1$-free) halting.
At $4.51\text{M}$ parameters ($\text{ctx}=512$, Exps.~091--092), serialized-init 3-seed replications across Japanese Wikipedia, English Wikipedia, and document-shuffled Python achieved $91.18\%$--$93.77\%$ Loop-1 row reduction, $0.000$ memory-isolation error across all 18 checks, consistent $0.8B$ dynamic-routing gains ($+1.47\%$ to $+2.61\%$ vs.\ static $F_{\mathrm{mix}}$, 3/3 seeds in every domain), and positive learned-boundary gains over \texttt{RandEMA} ($+0.26\%$ to $+2.34\%$).
Separately, under the earlier v1 single-seed configuration (Exp.~087, seed~67), frozen \texttt{dev} thresholds transferred in a one-shot evaluation to the 954-article Japanese Wikipedia \texttt{sealed\_test}.
In our formal 3-seed extrapolation to $15.84\text{M}$ parameters and $\text{ctx}=1024$ (Exp.~093, Japanese Wikipedia \texttt{dev}), \texttt{RefractLoop-Full} outperformed estimated training-FLOPs-matched $T_{\mathrm{std,eq,match}}$ at both $1.0B$ ($+1.5484\%$, 3/3 seeds) and nominal $0.8B$ ($+1.0160\%$, 3/3 seeds), retained $+1.4350\%$ $0.8B$ dynamic routing over self-$F_{\mathrm{mix}}$ (3/3), passed all 6/6 fixed-sequence memory-isolation checks ($0.000$), and reached $4.001\times$ prefill $p_{05}$ throughput and $1.114\times$ teacher-forced dynamic-halting decode speedup on a single Tesla~P40 (seed~67), while candidly recording a seed-dependent \texttt{Full} vs.\ \texttt{RandEMA} reversal ($-0.4039\%$ at Fixed-2).
Combined with our frozen-weight parent-bias intervention (Exp.~090B), fixed-sequence replay and stratification audit (Exp.~090C), single-seed Python loss breakdown (Exp.~092), and exploratory $96.70\text{M}$ check (Appendix~\ref{app:exp094}), these results establish both the practical single-conversation speedups and the exact structural boundaries of write-decoupled hierarchical recursion.

\bibliography{references_public}

@article{graves2016act,
  title   = {Adaptive Computation Time for Recurrent Neural Networks},
  author  = {Graves, Alex},
  journal = {arXiv preprint arXiv:1603.08983},
  year    = {2016}
}

@inproceedings{banino2021pondernet,
  title     = {{PonderNet}: Learning to Ponder},
  author    = {Banino, Andrea and Balaguer, Jan and Blundell, Charles},
  booktitle = {8th ICML Workshop on Automated Machine Learning (AutoML)},
  year      = {2021}
}

@inproceedings{deletang2024lmcompression,
  title     = {Language Modeling Is Compression},
  author    = {Del{\'e}tang, Gr{\'e}goire and Ruoss, Anian and Duquenne, Paul-Ambroise and Catt, Elliot and Genewein, Tim and Mattern, Christopher and Grau-Moya, Jordi and Wenliang, Li Kevin and Aitchison, Matthew and Orseau, Laurent and Hutter, Marcus and Veness, Joel},
  booktitle = {International Conference on Learning Representations (ICLR)},
  year      = {2024}
}

@article{hwang2025hnet,
  title   = {Dynamic Chunking for End-to-End Hierarchical Sequence Modeling},
  author  = {Hwang, Sukjun and Wang, Brandon and Gu, Albert},
  journal = {arXiv preprint arXiv:2507.07955},
  year    = {2025},
  note    = {H-Net}
}

@article{bae2025mor,
  title   = {Mixture-of-Recursions: Learning Dynamic Recursive Depths for Adaptive Token-Level Computation},
  author  = {Bae, Sangmin and Kim, Yujin and Bayat, Reza and Kim, Sungnyun and Ha, Jiyoun and Schuster, Tal and Fisch, Adam and Harutyunyan, Hrayr and Ji, Ziwei and Courville, Aaron and Yun, Se-Young},
  journal = {arXiv preprint arXiv:2507.10524},
  year    = {2025}
}

@article{singul1profiling2026,
  title   = {{Profiling Batch-1 Serving for a Frozen 552B Sparse MoE: Bandwidth Walls, Limits of Linear Reconstruction, and Geometry-Aware Approximations}},
  author  = {{chitatap\_lab}},
  journal = {arXiv preprint arXiv:2612.38926},
  year    = {2026},
  note    = {Version 2.0 subtitle (v1 released as \emph{Routed-Expert Orthogonality}); Concept DOI: \url{https://doi.org/10.5281/zenodo.25216581}; Zenodo v1 DOI: \url{https://doi.org/10.5281/zenodo.25216582}}
}

@misc{singul3staton2026,
  title        = {{Staton}: A Shared Free-Energy Functional for Constrained Sequence Operations, Relational Delegation, and Local Identification},
  author       = {{chitatap\_lab}},
  howpublished = {Zenodo preprint},
  year         = {2026},
  note         = {Concept DOI: \url{https://doi.org/10.5281/zenodo.25653290}; Version 1.1.0 DOI: \url{https://doi.org/10.5281/zenodo.25655038}}
}

@article{zheng2026tala,
  title   = {{Breaking the KV Cache Bottleneck in Looped Transformers with Shared Token Latents}},
  author  = {Zheng, Dehong and Zhu, Tong and Chai, Yunkai and Chen, Xiaoyang and He, Zefeng and Xu, Zhe and Hu, Xuyang and Zhang, Xinyu and Wu, Zongliang and Zhang, Zhongzhi and Luo, Yun and Li, Yafu and Cheng, Yu},
  journal = {arXiv preprint arXiv:2611.39694},
  year    = {2026}
}

\appendix
\section{Exploratory Scale Check at \texorpdfstring{$96.70\text{M}$}{96.70M} Parameters (Exp.~094)}
\label{app:exp094}

To provide an initial feasibility probe near the $100\text{M}$-parameter scale beyond the formal 3-seed $15.84\text{M}$ study of Section~\ref{sec:exp093}, we executed a single-seed (\texttt{seed=67}) exploratory comparison on one NVIDIA A100-SXM4-40GB GPU at $\text{ctx}=1024$ on Japanese Wikipedia (\texttt{wikimedia/wikipedia}, \texttt{20231101.ja}, shard~0, first 45k articles, $V=4{,}096$ BPE, $0/0$ 13-gram overlap, \texttt{dev} 320 articles, \texttt{sealed\_test} untouched).
We compared \texttt{RefractLoop-96.7M} ($96{,}698{,}694$ params) against a parameter-matched 16-layer $T_{\mathrm{std,eq}}$ ($96{,}646{,}528$ params, ratio $0.999461\times$) for 4,096 equal updates ($B_{\mathrm{eff}}=8, T=1024$, $33.55\text{M}$ exposed tokens; Stage~1 $2{,}048$ + Stage~2 $2{,}048$ updates).

\begin{table}[htbp]
\centering
\caption{\textbf{Exploratory single-seed results at $96.70\text{M}$ parameters, $\text{ctx}=1024$ (Exp.~094, A100, seed~67, 4,096 equal updates).} Values are exploratory point estimates transcribed from terminal output; per-article raw loss logs were not recovered, so 95\% CIs cannot be independently recomputed and are omitted. Here $B$ denotes Exp.~094's own Fixed-2 inference cost (distinct from Exp.~093's $B$).}
\label{tab:exp094_appendix}
\footnotesize
\resizebox{\textwidth}{!}{%
\begin{tabular}{@{}lcc@{}}
\toprule
Metric (Exp.~094, Single Seed 67, Exploratory) & Value & Notes / Scope \\
\midrule
Parameter Count (\texttt{RefractLoop} vs.\ $T_{\mathrm{std,eq}}$) & $96{,}698{,}694$ vs.\ $96{,}646{,}528$ & Ratio $0.999461\times$ \\
Memory Isolation ($|J-F|, |M-I|, |w_t|$, pre \& post) & $0.000 / 0.000 / 0.000$ & Fixed-sequence loss consistency \\
Loop-1 Row Reduction & $94.55\%$ & Upper-hierarchy KV rows removed \\
$T_{\mathrm{std,eq}}$ \texttt{dev} bpb (4,096 upd) & $1.922818$ & Equal-update baseline only \\
\texttt{RefractLoop} Fixed-2 \texttt{dev} bpb & $1.823756$ & $+5.1519\%$ vs.\ $T_{\mathrm{std,eq}}$ (point est.) \\
\texttt{RefractLoop} Closed-Loop $M$ \texttt{dev} bpb & $1.825968$ & At $0.8556B$ (own Fixed-2 unit; $+0.6356\%$ vs.\ $F_{\mathrm{mix}}$) \\
\bottomrule
\end{tabular}%
}
\end{table}

\paragraph{Exploratory Status and Methodological Caveats.}
These results are placed in the Appendix strictly as an exploratory check rather than formal evidence of scaling:
\begin{enumerate}
    \item \textbf{Transcribed Output Without Per-Article Raw Logs:} Because the remote runtime terminated before per-article raw loss records were archived locally, all values in Table~\ref{tab:exp094_appendix} are exploratory point estimates transcribed from terminal output; 95\% bootstrap confidence intervals cannot be independently recomputed and are therefore omitted.
    \item \textbf{Unverified Data/Order Alignment and Separate Preprocessing:} Exact input-order alignment across runs was not verified, and both the \texttt{dev} split and BPE tokenizer were constructed separately from Exp.~093.
    \item \textbf{Unmeasured Baselines and Non-Isolated Scale Effect:} Neither an estimated training-FLOPs-matched $T_{\mathrm{std,eq}}$ control nor single-conversation wall-clock throughput was measured at $96.70\text{M}$, and the $0.8556B$ closed-loop cost is normalized to Exp.~094's own Fixed-2 baseline (a different $B$ unit than Exp.~093). Consequently, the isolated effect of parameter scale cannot be separated from differences in preprocessing, batch size, and training schedule.
\end{enumerate}

\end{document}